%% file: main.tex
\documentclass[10pt,twocolumn,letterpaper]{article}

\usepackage[pagenumbers]{cvpr}

\usepackage{multirow}
\usepackage{tikz}
\usetikzlibrary{positioning,arrows.meta,calc,fit,backgrounds}
\usepackage{pifont}
\usepackage{enumitem}
\usepackage{float}

\newcommand{\labeled}[2]{%
  \begin{tikzpicture}
    \node[inner sep=0,anchor=south west] (img) at (0,0) {#1};
    \node[anchor=north west,fill=white,fill opacity=0.8,text opacity=1,
          inner sep=1.5pt,font=\tiny] at (img.north west) {#2};
  \end{tikzpicture}}
\newlength{\teaserh}
\newcommand{\methodname}{RigiTree\xspace}
\newcommand{\dataname}{ReplayDrive\xspace}
\newcommand{\myparagraph}[1]{\noindent\textbf{#1.}}

\definecolor{cvprblue}{rgb}{0.21,0.49,0.74}
\usepackage[pagebackref,breaklinks,colorlinks,allcolors=cvprblue]{hyperref}

\def\confName{CVPR}
\def\confYear{2027}

\begin{document}

\title{\methodname: Pose-Free 4D Reconstruction of Dynamic Urban Scenes\\
from a Moving Camera Rig}

\author{Vladislav Lomtev$^{1}$, Denys Nartsev$^{2}$, Marc Pollefeys$^{1,3}$, Xi Wang$^{2, 4}$ \\
$^{1}$ETH Zurich\qquad $^{2}$University of Ulm \qquad $^{3}$Microsoft Research \qquad $^{4}$ TUM \& MCML
}

\input{project/teaser}

\begin{abstract}
\input{project/0-abstract}
\end{abstract}

\section{Introduction}
\label{sec:intro}
\input{project/1-introduction}

\section{Related Work}
\label{sec:related}
\input{project/2-related_works}

\section{Method}
\label{sec:method}
\input{project/3-method}

\section{Experiments}
\label{sec:experiments}
\input{project/4-1-experiments_intro}

\subsection{Experimental setup}
\label{sec:setup}
\input{project/4-2-setup}

\input{project/4-3-experiments}

\section{Discussion and Future Work}
\label{sec:discussion}

\input{project/5-future_work}

\section{Limitations}
\label{sec:limitations}

\input{project/6-limitations}

\section{Conclusion}
\label{sec:conclusion}

\input{project/7-conclusions}

\section*{LLM Usage Statement}
\input{project/llm_statement}

{\small
\bibliographystyle{ieeenat_fullname_citeorder}
\bibliography{refs}
}

\appendix
\input{supp}

\end{document}

%% file: project/teaser.tex
\twocolumn[{%
\renewcommand\twocolumn[1][]{#1}%
\maketitle
\vspace{-6mm}
\begin{center}
  \captionsetup{type=figure}
  \begin{minipage}[c]{0.595\textwidth}
    \labeled{\includegraphics[width=\linewidth,height=\teaserh]{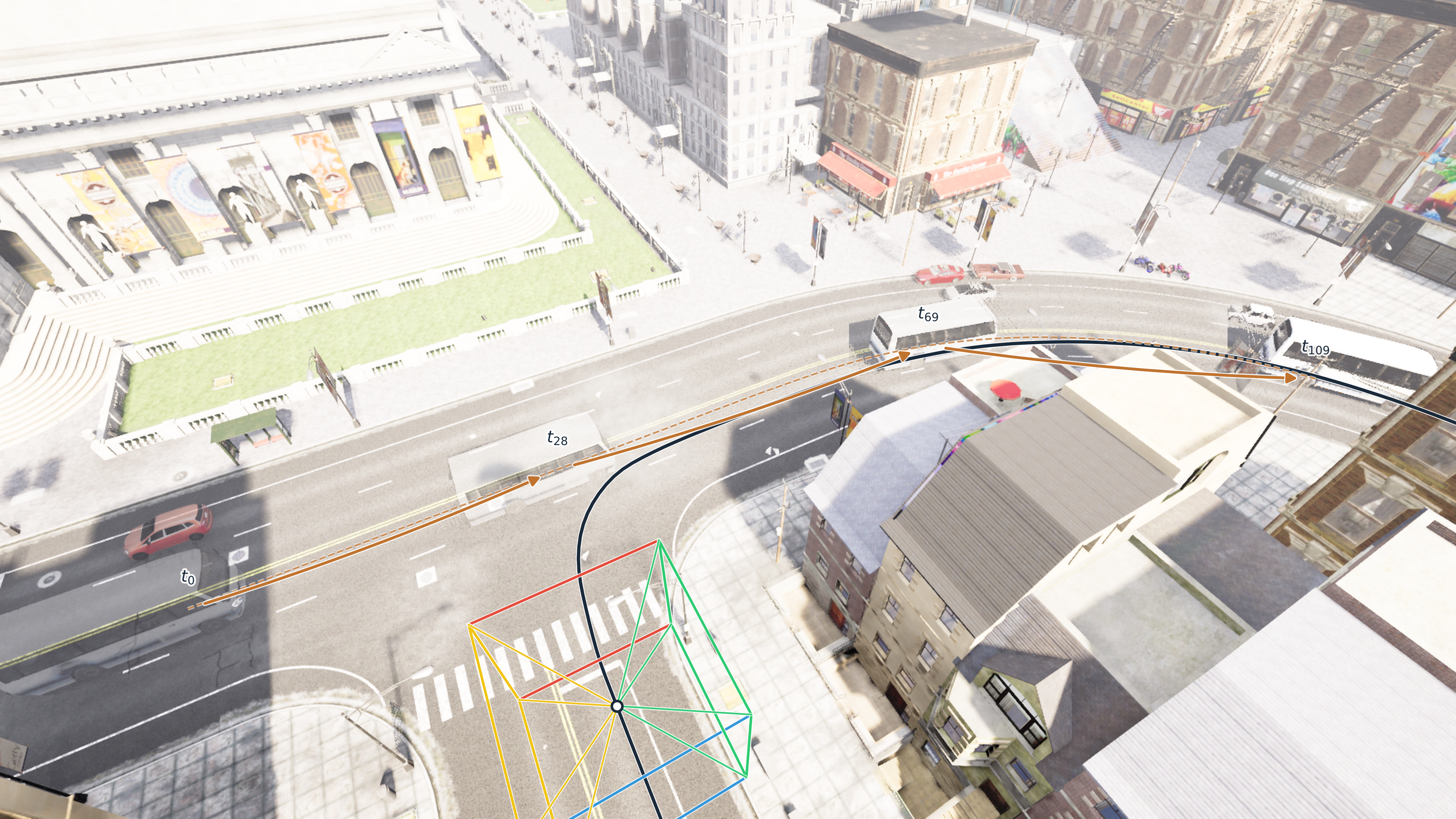}}{(a)}
  \end{minipage}\hfill
  \begin{minipage}[c]{0.395\textwidth}
    \labeled{\includegraphics[width=0.49\linewidth,height=\dimexpr0.5\teaserh-1pt\relax]{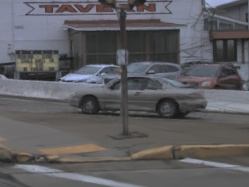}}{(b) Argoverse~2, two moments}\hfill
    \begin{tikzpicture}\node[inner sep=0,anchor=south west] at (0,0) {\includegraphics[width=0.49\linewidth,height=\dimexpr0.5\teaserh-1pt\relax]{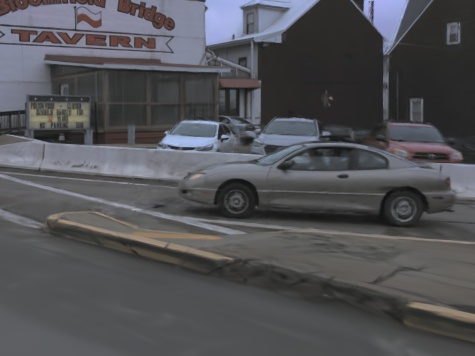}};\end{tikzpicture}\\[2pt]
    \labeled{\includegraphics[width=0.49\linewidth,height=\dimexpr0.5\teaserh-1pt\relax]{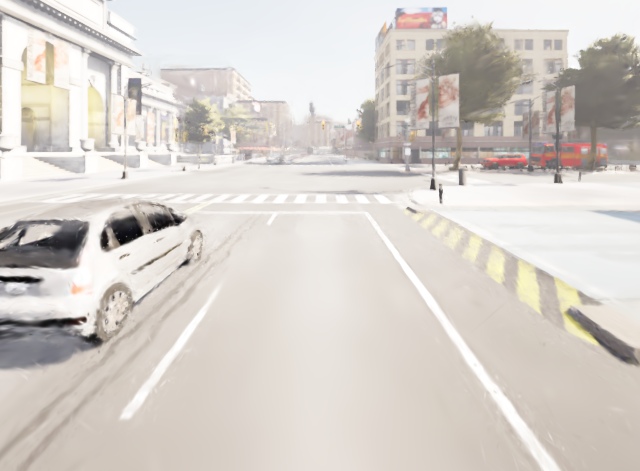}}{(c) \dataname{}, novel views}\hfill
    \begin{tikzpicture}\node[inner sep=0,anchor=south west] at (0,0) {\includegraphics[width=0.49\linewidth,height=\dimexpr0.5\teaserh-1pt\relax]{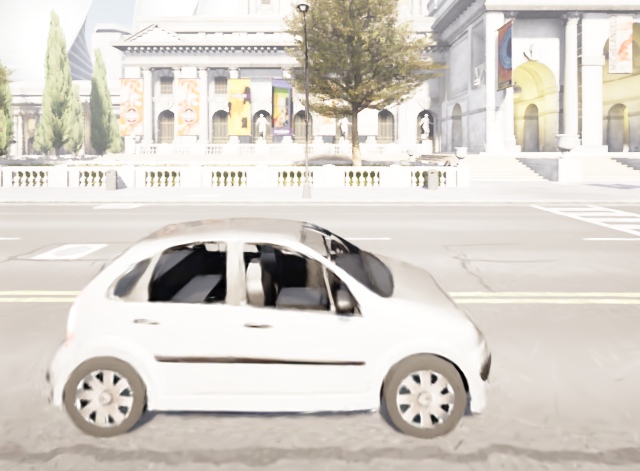}};\end{tikzpicture}
  \end{minipage}
  \vspace{-1mm}
  \captionof{figure}{\textbf{\methodname{} reconstructs dynamic urban scenes in 4D from the images of a moving camera rig alone.
  } (a)~From video of a moving rig, here the four cube faces of a $360^\circ$ camera, \methodname{} recovers one 4D scene: the static street, every moving car over time (one car shown at several moments) and the camera trajectory, estimated from the images. (b,~c)~Because all cameras share one trajectory and each car is followed across cameras as one object, the scene can be rendered at new moments on real Argoverse~2 data~(b) and from new viewpoints, on and away from the driven path, on \dataname{}~(c), with moving cars kept intact.}
  \label{fig:teaser}
\end{center}%
\vspace{2mm}
}]

%% file: project/0-abstract.tex
Reconstructing dynamic urban scenes from RGB videos requires disentangling camera motion, scene geometry, and object motion. Existing methods often simplify the task by relying on externally provided camera poses, LiDAR measurements, or object annotations.
We present \methodname, a method for reconstructing dynamic urban scenes as explicit 4D Gaussians using only images from a calibrated moving camera rig.
Our central insight is that all cameras of a rig share one body trajectory, which constrains the reconstruction. \methodname{} combines rig-aware structure-from-motion for pose estimation, cross-camera association that keeps a moving object as one track across camera views, and an ego-motion-compensated scene-flow test that also detects cars moving along the driving direction. To evaluate novel view synthesis away from the training path, we introduce \dataname, a CARLA benchmark.
We evaluate our approach using a single $360^\circ$ camera in \dataname{} and the surround-view camera rig of Argoverse~2.
\methodname reduces pose estimation error by an order of magnitude compared with single-camera estimation. With the same depth input, \methodname{} outperforms methods that use ground-truth poses and 3D bounding boxes on \dataname{}, both on and away from the training path. On real Argoverse~2 data, it also renders held-out frames with higher PSNR than box-based methods. These results show that camera rig geometry provides a powerful constraint for image-only 4D reconstruction of dynamic scenes. Code is available at \url{https://github.com/Irautak/Panoramic_rec4D}

%% file: project/1-introduction.tex
Reconstructing dynamic scenes as explicit 4D representations, re-renderable at new viewpoints and times, has advanced rapidly with Gaussian splatting~\cite{kerbl2023}.
This requires disentangling camera motion, scene geometry, and object motion. We study the task in its camera-only form: given video from a moving camera rig, cameras with known relative poses mounted on one body, reconstruct the static background and the moving actors as explicit 4D Gaussians, with camera poses estimated from the images.

The camera-only setting matters because much driving video, from camera-only vehicles and consumer cameras, is recorded without LiDAR or precise localisation.
And multi-camera rigs are the common capture setup~\cite{nuscenes,waymo,av2}.
At the simplest extreme, a single $360^\circ$ camera is itself a rig with its four horizontal cube faces sharing one optical center.

Without external camera poses, LiDAR measurements, or object bounding box annotations, the task of 4D reconstruction of dynamic scenes is hard.
Monocular methods~\cite{mosca,worldtree} assume one view per instant and struggle to track dynamic objects.
Multi-view methods estimate 3D geometry from images through feature matching across views;
however, rig cameras looking in different directions often have limited overlap in their views.

Existing methods therefore solve only parts of the task. Driving reconstructors~\cite{drivinggaussian,streetgaussians,omnire,pvg} handle camera rigs, but need camera poses from the vehicle's localisation and, mostly, tracked 3D boxes, often together with LiDAR; some refine the given poses~\cite{fischer2024dynamic}, but still start from them. Monocular and general dynamic reconstructors~\cite{mosca,worldtree,deformablegs} treat each moment as a single view. Multi-camera dynamic methods that do without given poses either assume the cameras stand still~\cite{nopo4d} or learn which objects move from box labels~\cite{dggt}, and those that allow moving cameras need known poses and overlapping views~\cite{sparsedyncams}. Methods that use the rig structure to estimate poses from images alone, including panoramic ones~\cite{colmap,rig3r,cubesplat,rigor}, reconstruct only static scenes; panoramic methods that do handle moving objects remove them~\cite{omnilocalrf}, rely on LiDAR~\cite{gslidar} or use static cameras~\cite{stitch4d}. To the best of our knowledge, no method reconstructs a dynamic scene from a moving rig without external poses, LiDAR, or labels at any stage.

We present \methodname, a method for reconstructing dynamic urban scenes as explicit 4D Gaussians using only images from a calibrated moving camera rig.
Our central insight is that all cameras of a rig share one body trajectory, which constrains every part of the reconstruction.
As a per-scene optimisation, \methodname{} needs no new architecture or training; only the ties between views change.
The shared trajectory, sampled at each camera's own timestamp, drives rig-aware structure-from-motion~\cite{colmap,glomap}. A training-free association, adapting tracklet stitching~\cite{huang2008robust}, keeps an object moving from one camera's view into the next as a single track.  An ego-motion-compensated scene-flow test~\cite{klappstein2009,lv2018} replaces the epipolar test and also detects dynamic objects moving along the same ego-motion direction.

We evaluate on two rigs: a moving $360^\circ$ camera on \dataname, a new benchmark built in CARLA~\cite{carla} with ground truth for every actor, replayable along novel paths, and the Argoverse~2 surround rig against state-of-the-art methods.
\methodname cuts pose error to $2.1$\,cm, $14\times$ below the best single-camera estimate, and the scene-flow test raises the overlap of detected moving regions with the true ones (IoU) from $25\%$ to $82\%$.
\methodname{} outperforms methods that rely on external poses or annotations in novel view synthesis on \dataname{} and on held-out Argoverse~2 frames. On \dataname, with its own estimated poses, \methodname leads every metric against competitors that use ground-truth poses and, where applicable, 3D boxes, and stays best away from the training path. On Argoverse~2, it surpasses the best box-based method by $1.1$\,dB in valid PSNR on held-out frames. ~%
In summary, we contribute:
\begin{itemize}[leftmargin=*,itemsep=1pt,topsep=2pt]
  \item \textbf{Label-free, pose-free 4D reconstruction on a moving rig}: bringing the rig structure into an existing monocular 4D reconstructor, with a motion test that catches dynamic objects along the ego-motion direction.
  \item \textbf{Cross-camera track association} that keeps consistent tracks for dynamic objects moving between views with little or no overlap.
  \item \textbf{Rig-aware pose estimation, dissected}: cross-camera matching together with the shared pose cuts the error $9\times$ on \dataname{} and $63\times$ on Argoverse~2 against independent cameras; estimated poses replace ground truth with negligible downstream change.
  \item \textbf{Evaluation on two rigs} using \dataname
  and Argoverse~2 against box-based and label-free methods shows the benefits of our proposed method \methodname.
\end{itemize}

%% file: project/2-related_works.tex
\methodname{} sits where five lines of work meet: it extends monocular dynamic reconstruction to rigs, addresses the task of multi-camera driving reconstructors without their inputs, relies on rig-aware pose estimation, shares its camera geometry with panoramic reconstruction, and links tracks across cameras; its evaluation needs simulated ground truth that no existing benchmark provides.

\myparagraph{Monocular dynamic reconstruction}
MoSca~\cite{mosca} lifts Gaussian splatting~\cite{kerbl2023} to dynamic scenes with a locally rigid motion scaffold fitted to one casual video from depth~\cite{metric3dv2}, track~\cite{cotracker3} and flow~\cite{raft2020} priors; WorldTree~\cite{worldtree}, which we extend, adds a temporal partition tree. Both pose every frame separately and find moving content with an epipolar test. We keep their priors and representation, but tie rig cameras to one body trajectory and replace the epipolar test with the ego-motion-compensated scene-flow residual~\cite{klappstein2009,lenz2011,lv2018}, which also detects motion along epipolar lines.

\myparagraph{Multi-camera dynamic reconstruction}
Driving reconstructors~\cite{drivinggaussian,streetgaussians,omnire,pvg}, three of which are our baselines, work on surround rigs, but take externally provided poses and typically LiDAR, and all but PVG separate actors with tracked 3D boxes. 4DGF~\cite{fischer2024dynamic} is closest in structure: like our shared trajectory, it poses cameras relative to the ego vehicle and refines the ego poses, but starts from external poses and box tracks. Pose-free feed-forward models~\cite{dggt,fruc} predict poses and dynamics but are trained on driving data, and DGGT learns its dynamic masks from box annotations. NoPo4D~\cite{nopo4d} needs no poses but assumes a static rig, and Ozeki~\etal~\cite{sparsedyncams}, who show that naive multi-camera MoSca degrades, need known poses and overlapping views. \methodname{} combines the rig structure of driving reconstructors with the pose-free setting of DGGT and FRUC; it requires no provided poses, LiDAR, boxes or training on driving data, and handles moving rigs whose views overlap little or not at all.

\myparagraph{Rig-aware pose estimation}
COLMAP~\cite{colmap} and GLOMAP~\cite{glomap} treat a rig as one body in bundle adjustment; we use them unchanged and dissect which part of this structure matters (Sec.~\ref{sec:poses}). Rig3R~\cite{rig3r} conditions a learned reconstructor on rig metadata. On-the-fly reconstruction~\cite{onthefly} is closest to our pipeline: it estimates the rig trajectory by multi-camera bundle adjustment while fitting Gaussians to rig video, and aligns uncalibrated cameras, but only with overlapping views. All of these target static scenes; \methodname{} applies the same rig constraint, with known calibration, to a rig moving through dynamic traffic.

\myparagraph{Panoramic reconstruction}
A single $360^\circ$ camera is the simplest rig we target, and panoramic methods either assume a static scene or avoid reconstructing what moves. Panoramic Gaussian splatting~\cite{omnigs,odgs}, including pose-free variants~\cite{pfgs360}, reconstructs static scenes, and PanoGS-SLAM~\cite{panogsslam} reports that pose conditioning improves with angular coverage, which motivates a panoramic rig. Cube-Splat~\cite{cubesplat} uses our geometry, four cube faces with one pose, and \methodname{} takes the next step it names: modelling dynamic objects and linking them across face seams. RIGOR~\cite{rigor} shows on real panoramic captures that the same shared-centre virtual rig improves trajectories, supporting our formulation beyond simulation, but masks people by class where \methodname{} detects moving objects without labels. Panoramic methods that face moving objects remove them ~\cite{omnilocalrf} or rely on LiDAR~\cite{gslidar}; Stitch4D~\cite{stitch4d}, closest in task, reconstructs dynamic urban scenes from panoramic video, but from static cameras at known locations, whereas \methodname{} uses one moving camera with estimated poses.

\myparagraph{Tracking across cameras}
Point trackers~\cite{cotracker,tapip3d} work within one video, leaving no correspondence across cameras. LAPA~\cite{lapa} associates tracks across overlapping cameras by 3D proximity rather than appearance, an insight we share, and COLMAP's rig-expanded matching~\cite{colmap} links static points across cameras. For moving points seen by cameras with little or no overlap, we instead adapt tracklet stitching~\cite{huang2008robust}, linking fragments by 3D position and velocity.

\myparagraph{Simulated ground truth}
Exact ground truth for moving actors on novel paths is practical only in simulation. Two works already generate dynamic ground truth in CARLA~\cite{carla}, but neither fits our task, so we build \dataname. The U-S4D benchmark of Stitch4D~\cite{stitch4d} records panoramic cameras at fixed locations, and the data-generation framework of Momentum~\cite{momentum} records fixed eight-camera rigs with one moving target camera for video generation; neither contains a moving rig whose poses must be estimated and whose views must be linked over time. \dataname{} follows a moving $360^\circ$ camera through traffic and replays its recorded traffic along novel test paths, providing exact poses, per-actor trajectories and instance labels to evaluate 4D reconstruction and pose estimation (Sec.~\ref{sec:setup}).

%% file: project/3-method.tex
\begin{figure*}[t]
\centering
\includegraphics[width=\linewidth]{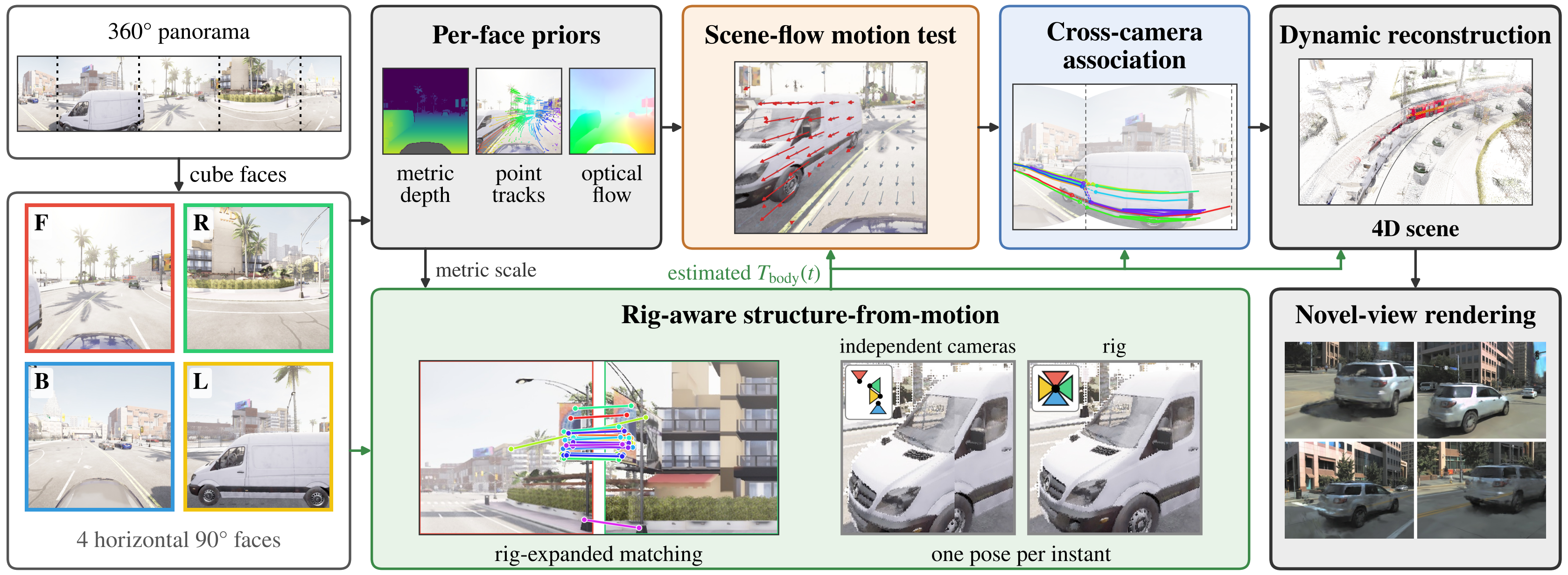}
\caption{\textbf{Overview of \methodname.}
\methodname reconstructs dynamic 4D scenes from panoramic images captured by a moving camera rig, exploiting the geometric constraints imposed by the rig structure.
The $360^\circ$ panorama is split into cube faces, so that each face can be processed as an ordinary perspective video. Per-face priors then give metric depth, point tracks, and optical flow for every face. Rig-aware structure-from-motion estimates one body pose per instant from the faces alone, with metric scale from the depth. These poses are used to separate camera motion from object motion. The scene-flow motion test
predicts where each point would appear if it were static, and labels it as moving when the observed position departs from this prediction. Cross-camera association then links the tracks of each moving object across faces.
Dynamic reconstruction builds the 4D scene from these trajectories: static 3D Gaussians model the background, and dynamic Gaussians are attached to a motion scaffold whose nodes follow the linked trajectories, so each object moves as one consistent set of Gaussians from face to face, enabling rendering from novel viewpoints.
}
\label{fig:pipeline}
\end{figure*}

\methodname{} keeps the WorldTree reconstructor~\cite{worldtree} and changes three parts: how moving content is detected, how the cameras of the rig are tied together, and where the poses come from. Fig.~\ref{fig:pipeline} gives an overview. Every camera enters as an ordinary perspective frame, posed through one shared body trajectory (Sec.~\ref{sec:static}), so every prior runs on it unchanged. Each camera is processed as its own video: Metric3D~v2~\cite{metric3dv2} gives depth, CoTracker~\cite{cotracker} point tracks and RAFT~\cite{raft2020} optical flow. The scene-flow test labels tracks static or dynamic (Sec.~\ref{sec:tracking}), and dynamic fragments are linked across cameras (Sec.~\ref{sec:static}). Gaussians attached to a motion scaffold built from the dynamic tracks are then fitted photometrically~\cite{kerbl2023,mosca,worldtree}, with the dynamic ones confined to the moving mask; on real data we add a sky model and a per-camera affine colour correction, as in OmniRe~\cite{omnire}. The dynamic scene is indexed by body time, so all cameras of one instant constrain the same scene state. Poses come from rig-aware structure-from-motion (Sec.~\ref{sec:poses}) and stay fixed during the fit.

\subsection{Detecting moving traffic}
\label{sec:tracking}

Per-camera point tracks~\cite{cotracker} supply the candidates, and a scene-flow test~\cite{klappstein2009,lenz2011,lv2018} supplies the decision at two levels: at pixel level to seed dynamic tracks, and at track level to label each track for the scaffold. The epipolar test of MoSca and WorldTree~\cite{mosca,worldtree} measures only the distance to the epipolar line and is therefore blind to motion along it, the common case for traffic moving with or against the ego vehicle. The scene-flow test instead measures the full displacement from where a static point would appear.

For a pixel $\mathbf{x}$ of camera $c$ with depth $d$ in frame $t$, the pixel it would reach in the next frame $t'$ of the same camera if it were static is
\begin{equation}
  \hat{\mathbf{x}} = \pi\!\left(\mathbf{K}\,E_c^{-1}\,T_{\mathrm{body}}(t'_c)^{-1}\,T_{\mathrm{body}}(t_c)\,E_c\,d\,\mathbf{K}^{-1}\tilde{\mathbf{x}}\right),
  \label{eq:static-reprojection}
\end{equation}
where $\tilde{\mathbf{x}}$ denotes homogeneous pixel coordinates, $\mathbf{K}$ the intrinsic matrix, $\pi$ the perspective projection, $E_c$ the camera-to-body extrinsics of camera $c$, and $T_{\mathrm{body}}(t_c)$ the body-to-world pose at its exposure time $t_c$ (Sec.~\ref{sec:static}); the observed position $\mathbf{x}'$ is given by optical flow. The point is labelled moving when its observed position departs from this prediction,
\begin{equation}
  m(\mathbf{x}) = \big[\,\|\mathbf{x}'-\hat{\mathbf{x}}\|_2 > \tau\,\big],
  \label{eq:motion-test}
\end{equation}
with a threshold $\tau$ set on one Argoverse~2 log not used for evaluation and kept for all data. A track is labelled dynamic when most of its samples are moving. With simulator depth, the 3D displacement between the two lifted points is thresholded instead.

\subsection{The rig}
\label{sec:static}

\paragraph{One pose per instant.} We replace the independent per-frame cameras of all views with a single body trajectory $T_{\mathrm{body}}(t)$ and fixed extrinsics $E_c$ from the rig calibration, so camera $c$ is posed as $T_{\mathrm{body}}(t_c)\,E_c$ at its exposure time $t_c$. Cameras of one instant can then no longer disagree about where the vehicle was. The cube faces expose together; the Argoverse~2 cameras fire in turn, so $T_{\mathrm{body}}$ is interpolated to each camera's own timestamp.

\paragraph{Matching cameras against each other.} Structure-from-motion matches only nominated image pairs; when each camera is processed independently, the rig reconstructs as nearly separate components. Since every image belongs to a frame, the set of cameras exposed at one instant, a nominated pair can be expanded to every combination of the two frames' cameras, up to sixteen pairs on the cube rig. Wrong pairings yield no geometrically verified inliers and are discarded, while correct ones tie the cameras together: as the vehicle drives forward, the front camera sees at time $t$ what a side camera sees at $t+k$.

\paragraph{Cross-camera association.} Dynamic trackers run per camera, so a surface point leaving one view is re-initialised as an unrelated track in the next, and no dynamic track spans two cameras. The association needs no training; each sample is lifted to a metric 3D position through the shared trajectory. With little or no overlap there is no same-instant correspondence; the signal is temporally offset, since a point leaving one view enters the next a moment later. We therefore carry the earlier fragment forward along its velocity and compare it with the later one at common instants.

Formally, let $\mathbf{X}_a(t)$ be the metric 3D position of fragment $a$, $\mathbf{V}_a(t)$ its finite-difference velocity and $t_a$ its last sample. For a fragment $b$ from another camera that starts at most $G$ body times after $t_a$, we use $\hat{\mathbf{X}}_a(t)=\mathbf{X}_a(t_a)+(t-t_a)\,\mathbf{V}_a(t_a)$ for $t>t_a$ and the observed positions where the two fragments overlap, and accept $(a,b)$ as a candidate if, over the first $W$ samples $\mathcal{T}_{ab}$ of $b$,
\begin{equation}
  \scalebox{0.88}{$\displaystyle \max_{t\in\mathcal{T}_{ab}}\|\hat{\mathbf{X}}_a(t)-\mathbf{X}_b(t)\| < r,\;\; \max_{t\in\mathcal{T}_{ab}}\|\mathbf{V}_a(t_a)-\mathbf{V}_b(t)\| < \nu,$}
  \label{eq:assoc-gate}
\end{equation}
with distance and velocity thresholds $r$ and $\nu$. Candidates are resolved one-to-one by the Hungarian algorithm on the mean distance $c_{ab}=|\mathcal{T}_{ab}|^{-1}\sum_{t\in\mathcal{T}_{ab}}\|\hat{\mathbf{X}}_a(t)-\mathbf{X}_b(t)\|$, as in tracklet stitching~\cite{huang2008robust}, giving each fragment at most one predecessor and one successor so that a track can chain across several cameras.

\subsection{Rig-aware pose estimation}
\label{sec:poses}

We estimate all poses without external localisation, with the rig support of COLMAP~\cite{colmap,colmapsoftware}. Intrinsics and rig extrinsics are held fixed and no pose enters the estimator. Metric scale comes from the median ratio of input depth to triangulated depth, with no alignment; poses at unregistered or outlying body times are interpolated. We compare COLMAP's incremental mapper~\cite{colmap} with the global mapper GLOMAP~\cite{glomap}, and, to separate the two rig mechanisms, three variants: independent cameras, rig-expanded matching without the shared pose at mapping time, and both together; the pipeline uses the full rig with GLOMAP. The estimated poses then replace ground truth throughout the pipeline, and every pose-dependent step, from the seeding of dynamic tracks to every metric, is recomputed.

%% file: project/4-1-experiments_intro.tex
Five experiments test the claims: reconstruction against existing methods on \dataname{} (Table~\ref{tab:main}) and away from the training path (Table~\ref{tab:nvs-distance}), the same comparison on real data (Table~\ref{tab:av2}), pose estimation (Table~\ref{tab:poses}), and label-free detection of moving traffic (Table~\ref{tab:detector}).

%% file: project/4-2-setup.tex
\paragraph{Rigs.} We evaluate on two rigs. The first is a $360^\circ$ camera simulated in CARLA~\cite{carla} as a cubemap whose faces share one optical centre and tile the surround without overlap; we use its four horizontal faces. The second is the seven-camera surround rig of Argoverse~2~\cite{av2}, whose neighbouring cameras overlap slightly and are exposed in turn, which our per-camera timestamps handle; its cameras are resampled to one common pinhole model.

\paragraph{\dataname.} \dataname{} follows the $360^\circ$ camera through town traffic and provides what real data cannot: exact poses, depth, instance segmentation and the trajectory of every actor. Replaying its recorded traffic along new ego paths gives ground truth away from the training trajectory. It has $5$ sequences of $200$ frames in two towns with $199$ vehicle actors; every eighth front-face frame is held out, leaving $775$ training and $25$ test views per sequence. On Argoverse~2 we use the ten sequences selected by NeuRAD~\cite{neurad}; they test whether the gains carry over to a real rig, including cameras withheld from training, which driving reconstructors rarely report.

\paragraph{Poses and baselines.} \emph{Ground-truth} poses are the simulator's; \emph{external} poses come from the vehicle's localisation and serve as the competitors' input and as our \emph{reference} on Argoverse~2; \emph{estimated} poses are ours (Sec.~\ref{sec:poses}). Competitors receive ground-truth poses on \dataname{} and external poses on Argoverse~2; \methodname{} uses its estimated poses on \dataname{} and external poses on Argoverse~2, unless stated otherwise. Internal baselines are the front face alone (mono) and all cameras without association (rig base). Competitors are two box-based methods, OmniRe~\cite{omnire} (without its body model), and Street Gaussians~\cite{streetgaussians}, and the label-free PVG~\cite{pvg} and Deformable-GS~\cite{deformablegs}. With \emph{matched inputs}, all methods receive the same Metric3D~v2 depth, back-projected to a point cloud for the competitors; with \emph{native inputs}, used on \dataname{}, they receive simulator depth instead. On Argoverse~2, we hold out every eighth frame of the front-left and front-right cameras and, in a separate test, both side cameras entirely.

\paragraph{Metrics.} Reconstruction is scored by PSNR and SSIM over the full image, PSNR over valid pixels (finite depth, no sky, no ego vehicle; \emph{Valid}) and PSNR over moving actors (\emph{Dyn}), taken from instance labels on \dataname{} and from projected 3D boxes of actors moving at least $1$\,m at $1$\,m/s on Argoverse~2. Moving-region masks are scored by precision, recall and IoU, and poses by translation and rotation error after $\mathrm{Sim}(3)$ alignment. We report means over sequences.

%% file: project/4-3-experiments.tex
\setcounter{dbltopnumber}{2}\setcounter{topnumber}{3}\setcounter{totalnumber}{4}
\renewcommand{\dbltopfraction}{0.9}\renewcommand{\topfraction}{0.9}\renewcommand{\textfraction}{0.07}
\renewcommand{\floatpagefraction}{0.8}\renewcommand{\dblfloatpagefraction}{0.8}
\subsection{Comparison on \dataname}
\label{sec:exp-main}

Table~\ref{tab:main} reports held-out views of the front camera, means over sequences. Matched inputs are the camera-only setting we target: there \methodname{}, with its own estimated poses, leads every metric, by $1.3$\,dB on valid pixels and $0.8$\,dB on moving actors, although the competitors use ground-truth poses and, for OmniRe and Street Gaussians, ground-truth 3D boxes. The native block is an oracle setting with identical inputs for all methods, simulator depth and ground-truth poses: there \methodname{} also leads every metric, by $0.4$\,dB on valid pixels and $1.3$\,dB on moving actors. Fig.~\ref{fig:comparison} (top) shows renderings.

\begin{table}[!t]
  \centering
  \caption{\textbf{Reconstruction on \dataname{}, held-out views.} Rendering front-camera frames held out in time tests how well the fitted 4D scene fills the gaps between training frames, both for the whole scene and for moving actors. Valid: PSNR over pixels with finite depth, excluding the sky and the recording car's own body; Dyn: PSNR over moving actors only. Competitors use ground-truth poses; \methodname{} uses its own estimated poses with Metric3D depth and ground-truth poses with simulator depth.}
  \footnotesize
  \setlength{\tabcolsep}{3pt}
  \begin{tabular*}{\columnwidth}{@{\extracolsep{\fill}}lcccc@{}}
  \toprule
  Method & PSNR$\uparrow$ & SSIM$\uparrow$ & Valid$\uparrow$ & Dyn$\uparrow$ \\
  \midrule
  \multicolumn{5}{@{}l}{\emph{Matched inputs: Metric3D depth for all}} \\
  OmniRe~\cite{omnire} & 20.83 & 0.781 & 24.51 & 17.27 \\
  Street Gaussians~\cite{streetgaussians} & 20.84 & 0.781 & 24.53 & 17.21 \\
  PVG~\cite{pvg} & 20.54 & 0.751 & 23.83 & 17.84 \\
  Deformable-GS~\cite{deformablegs} & 20.77 & 0.772 & 24.15 & 16.21 \\
  \textbf{Ours} & \textbf{21.35} & \textbf{0.831} & \textbf{25.83} & \textbf{18.68} \\
  \midrule
  \multicolumn{5}{@{}l}{\emph{Native inputs: simulator depth for all}} \\
  OmniRe~\cite{omnire} & 21.59 & 0.822 & 26.47 & 18.11 \\
  Street Gaussians~\cite{streetgaussians} & 21.49 & 0.822 & 26.34 & 18.12 \\
  PVG~\cite{pvg} & 21.23 & 0.803 & 25.79 & 18.58 \\
  Deformable-GS~\cite{deformablegs} & 21.26 & 0.812 & 25.84 & 15.74 \\
  \textbf{Ours} & \textbf{21.90} & \textbf{0.856} & \textbf{26.83} & \textbf{19.85} \\
  \bottomrule
  \end{tabular*}
  \vspace{-1mm}
  \label{tab:main}
  \end{table}

\begin{figure*}[!t]
\centering
\setlength{\tabcolsep}{1pt}
\begin{tabular}{rccccc}
 & \scriptsize GT & \scriptsize OmniRe & \scriptsize Street Gaussians & \scriptsize PVG & \scriptsize {\methodname{}~(Ours)} \\
 & \includegraphics[width=0.185\linewidth]{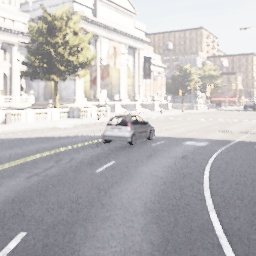} & \includegraphics[width=0.185\linewidth]{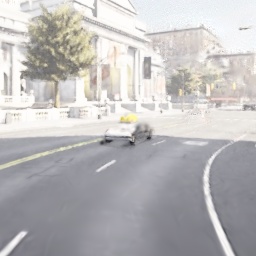} & \includegraphics[width=0.185\linewidth]{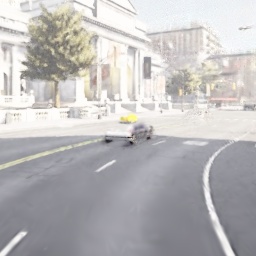} & \includegraphics[width=0.185\linewidth]{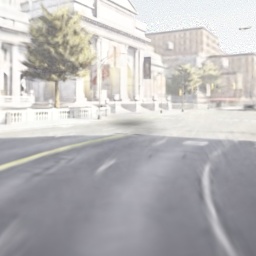} & \includegraphics[width=0.185\linewidth]{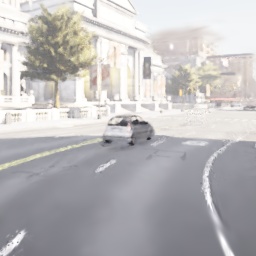} \\[1pt]
\raisebox{0pt}[0pt][0pt]{\rotatebox{90}{\makebox[\dimexpr0.37\linewidth+1pt\relax][c]{\scriptsize \dataname}}} & \includegraphics[width=0.185\linewidth]{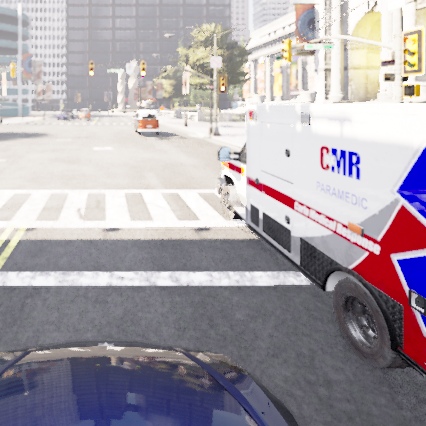} & \includegraphics[width=0.185\linewidth]{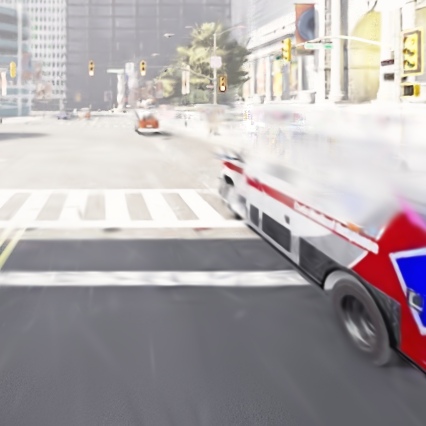} & \includegraphics[width=0.185\linewidth]{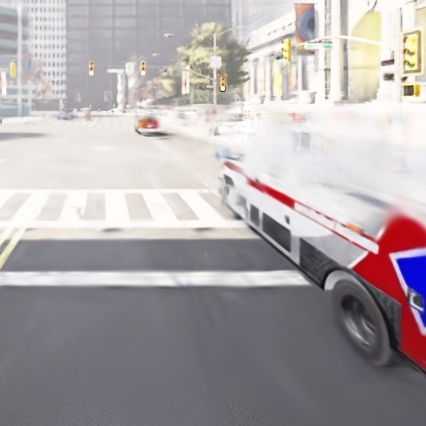} &
  \includegraphics[width=0.185\linewidth]{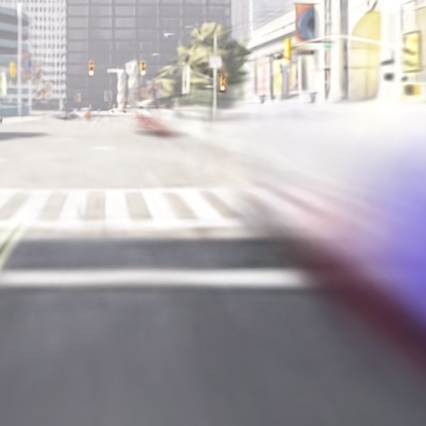} & \includegraphics[width=0.185\linewidth]{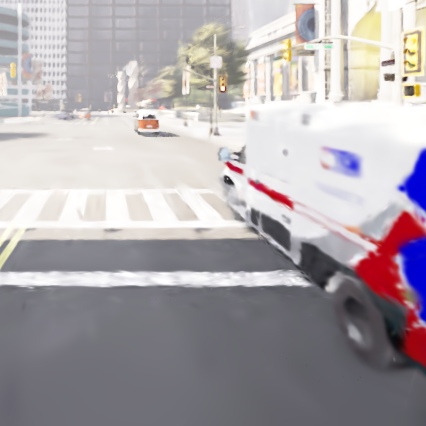} \\[1pt]
 & \includegraphics[width=0.185\linewidth]{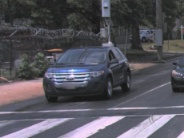} & \includegraphics[width=0.185\linewidth]{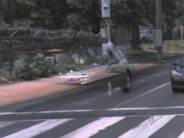} & \includegraphics[width=0.185\linewidth]{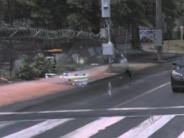} & \includegraphics[width=0.185\linewidth]{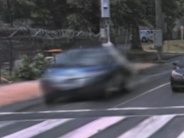} & \includegraphics[width=0.185\linewidth]{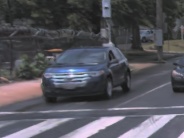} \\[1pt]
\raisebox{0pt}[0pt][0pt]{\rotatebox{90}{\makebox[\dimexpr0.2775\linewidth+1pt\relax][c]{\scriptsize Argoverse~2}}} & \includegraphics[width=0.185\linewidth]{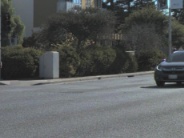} & \includegraphics[width=0.185\linewidth]{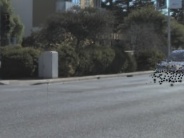} & \includegraphics[width=0.185\linewidth]{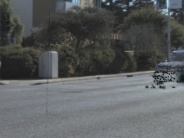} & \includegraphics[width=0.185\linewidth]{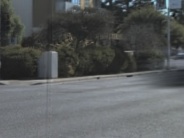} & \includegraphics[width=0.185\linewidth]{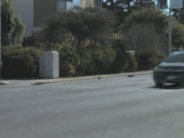} \\
\end{tabular}
\vspace{-2mm}
\caption{\textbf{Qualitative comparison under matched inputs.} Each panel is a crop around the largest moving actor in a held-out view, at render resolution. Top two rows: \dataname{}. Bottom two rows: Argoverse~2, front-left camera, frames never seen in training. Here, OmniRe and Street Gaussians lose the moving car or break it into splats, PVG blurs or loses it, and \methodname{} keeps it.}
\label{fig:comparison}
\end{figure*}

\subsection{Away from the training path}
\label{sec:exp-offpath}

Held-out views lie on the training trajectory, where interpolation suffices. Table~\ref{tab:nvs-distance} therefore renders each model along a path offset laterally by up to $1.2$\,m ($25$\,m period) and scores $200$ views per sequence against a CARLA re-render of that path with the recorded traffic replayed, so only the viewpoint changes; inputs are native. \methodname{} stays best both on and off the path, in PSNR and on moving actors.

\begin{table}[!t]
\centering
\caption{\textbf{Rendering away from the training path on \dataname{}.} Rendering from viewpoints never driven tests how complete the reconstructed scene is beyond the training views. Unlike real driving logs, \dataname{} makes this measurable: CARLA replays the same traffic along a path shifted sideways by up to $1.2$\,m, so only the viewpoint changes. All methods use simulator depth and ground-truth poses; Dyn as in Table 1.}
\footnotesize
\setlength{\tabcolsep}{3pt}
\begin{tabular*}{\columnwidth}{@{\extracolsep{\fill}}lcccc@{}}
\toprule
 & \multicolumn{2}{c}{on path} & \multicolumn{2}{c}{off path ($1.2$\,m)} \\
\cmidrule(lr){2-3}\cmidrule(lr){4-5}
Method & PSNR$\uparrow$ & Dyn$\uparrow$ & PSNR$\uparrow$ & Dyn$\uparrow$ \\
\midrule
OmniRe~\cite{omnire} & 21.59 & 18.11 & 20.43 & 16.97 \\
Street Gaussians~\cite{streetgaussians} & 21.49 & 18.12 & 20.37 & 16.78 \\
PVG~\cite{pvg} & 21.23 & 18.58 & 19.56 & 15.50 \\
Deformable-GS~\cite{deformablegs} & 21.26 & 15.74 & 20.23 & 13.98 \\
\midrule
\textbf{Ours} & \textbf{21.90} & \textbf{19.85} & \textbf{20.59} & \textbf{17.31} \\
\bottomrule
\end{tabular*}
\vspace{-1mm}
\label{tab:nvs-distance}
\end{table}

\subsection{Real data: Argoverse~2}
\label{sec:av2}

Table~\ref{tab:av2} repeats the comparison on real data with matched inputs and external poses, on held-out frames and on cameras never seen in training, as means over logs and both test cameras. On held-out frames, \methodname{} leads the valid PSNR by $1.1$\,dB over the best competitor, OmniRe, and trails it by $0.4$\,dB on moving actors, without using its 3D boxes. Held-out cameras test extrapolation to views never trained on: there \methodname{} stays ahead of the label-free PVG, is on par with Deformable-GS on valid pixels and slightly ahead on moving actors, but trails the box methods by $0.3$ to $0.4$\,dB on valid pixels and $0.3$ to $0.8$\,dB on moving actors. Fig.~\ref{fig:comparison} (bottom rows) shows two held-out frames.

\begin{table}[!t]
\centering
\caption{\textbf{Reconstruction on Argoverse~2.} Real logs test whether the reconstruction carries over to a real seven-camera rig. Held-out frames (every eighth frame of the front-left and front-right cameras) test filling gaps in time; held-out cameras (both side cameras, never seen in training) test rendering whole views the model never observed. All methods use Metric3D depth and the logged vehicle poses. Valid and Dyn as in Table 1; Dyn averages only test cameras that show moving actors.}
\footnotesize
\setlength{\tabcolsep}{3pt}
\begin{tabular*}{\columnwidth}{@{\extracolsep{\fill}}lcccc@{}}
\toprule
 & \multicolumn{2}{c}{held-out frames} & \multicolumn{2}{c}{held-out cameras} \\
\cmidrule(lr){2-3}\cmidrule(lr){4-5}
Method & Valid$\uparrow$ & Dyn$\uparrow$ & Valid$\uparrow$ & Dyn$\uparrow$ \\
\midrule
OmniRe~\cite{omnire} & 25.62 & \textbf{21.09} & 18.77 & \textbf{17.40} \\
Street Gaussians~\cite{streetgaussians} & 25.50 & 20.50 & \textbf{18.87} & 16.91 \\
PVG~\cite{pvg} & 25.13 & 19.54 & 17.40 & 16.34 \\
Deformable-GS~\cite{deformablegs} & 25.10 & 18.04 & 18.55 & 16.38 \\
\midrule
\textbf{Ours} & \textbf{26.77} & 20.68 & 18.51 & 16.58 \\
\bottomrule
\end{tabular*}
\vspace{-1mm}
\label{tab:av2}
\end{table}

\subsection{Pose estimation}
\label{sec:exp-poses}

Without initial poses (Table~\ref{tab:poses}), on \dataname{}, the full rig with the global mapper reaches $2.11$\,cm after $\mathrm{Sim}(3)$ alignment. Added in sequence, matching the cameras against each other cuts the error $3.0\times$ and the shared body pose a further $2.9\times$. On the front camera alone, where a monocular estimator is applicable, DROID-SLAM~\cite{droid} reaches $36.9$\,cm and COLMAP with the global mapper $29.7$\,cm; the rig constraint is what brings the error to the centimetre range. Rerunning the full pipeline with these poses, unaligned and with every pose-dependent step recomputed, changes the fit mask by under two points (Table~\ref{tab:detector}): replacing ground-truth poses costs almost nothing. On Argoverse~2, measured against the vehicle localisation over five logs, the rig constraint is again decisive: incremental mapping reaches $5.2$\,cm and $0.16^\circ$ with every log registered, $63\times$ below independent cameras. Unlike on \dataname{}, matching the cameras against each other alone is unstable on real data: without a shared body pose, cross-camera links can tie wrong structure together, and only the shared pose makes them reliable.

\begin{table}[!t]
\centering
\caption{\textbf{Pose error from no initialisation,} after $\mathrm{Sim}(3)$ alignment. This table measures how accurate the estimated poses are and what each rig component contributes. Independent: every camera posed separately; rig matching: images also matched across cameras, which links the cameras but still lets each take its own pose; rig constraint (our method): one shared body pose per instant with fixed extrinsics, which forces all cameras of an instant to agree, so wrong cross-camera links cannot pull them apart. Reference poses: simulator ground truth on \dataname{}, vehicle localisation on Argoverse~2.}
\footnotesize
\setlength{\tabcolsep}{3pt}
\begin{tabular*}{\columnwidth}{@{\extracolsep{\fill}}lcc@{}}
\toprule
Configuration & transl.\ (cm)$\downarrow$ & rot.\ (deg)$\downarrow$ \\
\midrule
\multicolumn{3}{@{}l}{\emph{Monocular, front camera only}} \\
DROID-SLAM~\cite{droid} & 36.88 & 0.556  \\
COLMAP, incremental & 36.80 & 0.714 \\
COLMAP, GLOMAP & 29.72 & 0.506  \\
\midrule
\multicolumn{3}{@{}l}{\emph{Full rig, COLMAP incremental mapper}} \\
independent & 22.05 & 0.504  \\
$+$ rig matching & \phantom{0}7.31 & 0.155  \\
$+$ rig constraint & \phantom{0}2.50 & 0.064  \\
\multicolumn{3}{@{}l}{\emph{Full rig, global mapper (GLOMAP)}} \\
independent & 14.46 & 0.188  \\
full rig & \textbf{\phantom{0}2.11} & \textbf{0.055}  \\
\midrule
\multicolumn{3}{@{}l}{\emph{Argoverse~2, COLMAP incremental mapper}} \\
independent & 327.98 & 5.100 \\
$+$ rig matching & 395.07 & 5.445 \\
$+$ rig constraint & \phantom{00}5.19 & 0.156 \\
\bottomrule
\end{tabular*}
\vspace{-1mm}
\label{tab:poses}
\end{table}

\subsection{Detecting moving traffic}
\label{sec:exp-detector}

Table~\ref{tab:detector} evaluates the seeding mask, which decides where dynamic tracks are densified, and the fit mask, which confines the dynamic Gaussians. Replacing the epipolar test with the scene-flow test raises IoU from $10.9\%$ to $38.7\%$ for the seeding mask and from $25.2\%$ to $82.2\%$ for the fit mask. Panoramic input drives the gain in precision, $85.9\%$ against $62.1\%$ for monocular input at comparable recall; the full rig adds recall and IoU over the rig base. OneFormer~\cite{oneformer}, a Cityscapes-pretrained segmenter whose movable classes are all taken as moving, scores higher on these clips, but it needs semantic labels and cannot tell a parked vehicle from a driving one, whereas our test detects motion directly, without labels. Fig.~\ref{fig:masks} shows the masks.

\begin{table}[!t]
\centering
\caption{\textbf{Label-free detection of moving traffic on \dataname{}.} Two masks decide which parts of the scene are modelled as moving: the seeding mask chooses where dynamic tracks are densified, and the fit mask confines the dynamic Gaussians. This table measures how well each mask finds moving traffic without semantic labels, scored against the simulator's moving-actor labels. Bold: best label-free result.}
\footnotesize
\setlength{\tabcolsep}{3pt}
\begin{tabular*}{\columnwidth}{@{\extracolsep{\fill}}lcccccc@{}}
\toprule
 & \multicolumn{3}{c}{seeding mask (\%)} & \multicolumn{3}{c}{fit mask (\%)} \\
\cmidrule(lr){2-4}\cmidrule(lr){5-7}
Variant & P$\uparrow$ & R$\uparrow$ & IoU$\uparrow$ & P$\uparrow$ & R$\uparrow$ & IoU$\uparrow$ \\
\midrule
Rig, epipolar test & 18.2 & 21.5 & 10.9 & 26.1 & 88.1 & 25.2 \\
Rig, OneFormer~\cite{oneformer} & -- & -- & -- & 93.7 & 96.8 & 90.8 \\
Mono & 55.3 & 51.8 & 36.5 & 62.1 & 94.6 & 59.9 \\
Rig base & -- & -- & -- & 85.9 & 93.5 & 81.1 \\
\textbf{Rig}, GT poses & 72.4 & 45.4 & 38.7 & \textbf{85.9} & \textbf{95.9} & \textbf{82.2} \\
\textbf{Rig}, estimated poses & -- & -- & -- & 85.7 & 93.8 & 81.1 \\
\bottomrule
\end{tabular*}
\vspace{-1mm}
\label{tab:detector}
\end{table}

\begin{figure*}[!t]
  \centering
  \setlength{\tabcolsep}{1pt}
  \begin{tabular}{ccccc}
  \scriptsize RGB & \scriptsize GT moving & \scriptsize epipolar test & \scriptsize ours, mono & \scriptsize ours, rig \\
  \includegraphics[width=0.19\linewidth]{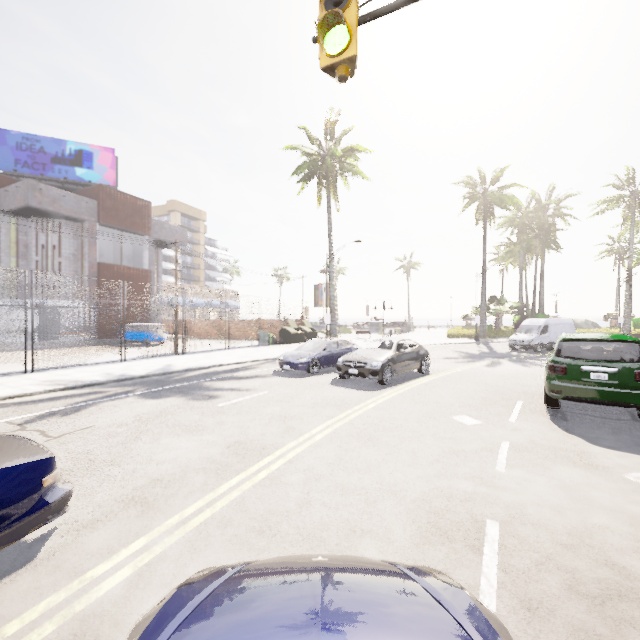} & \includegraphics[width=0.19\linewidth]{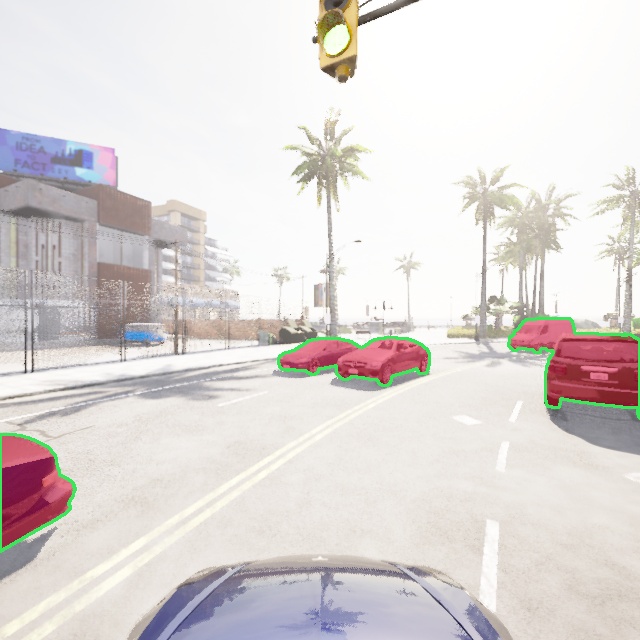} & \includegraphics[width=0.19\linewidth]{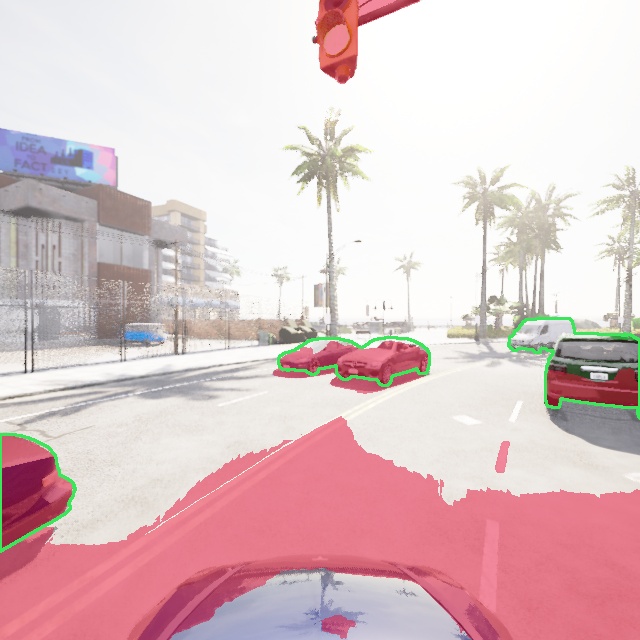} & \includegraphics[width=0.19\linewidth]{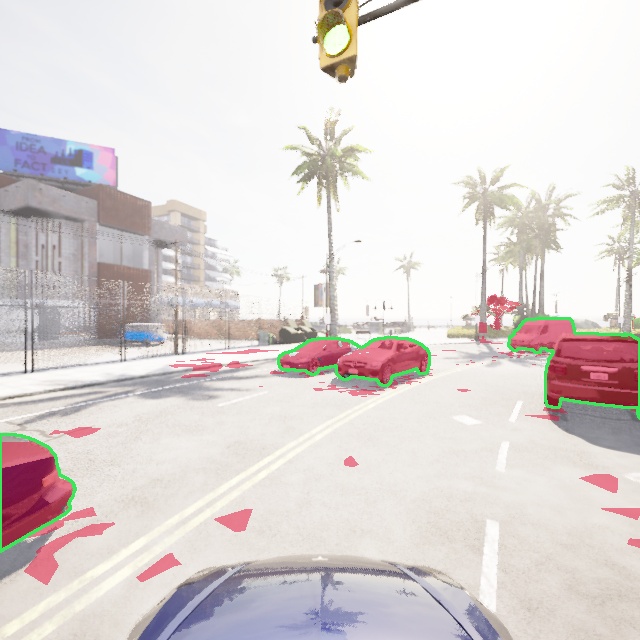} & \includegraphics[width=0.19\linewidth]{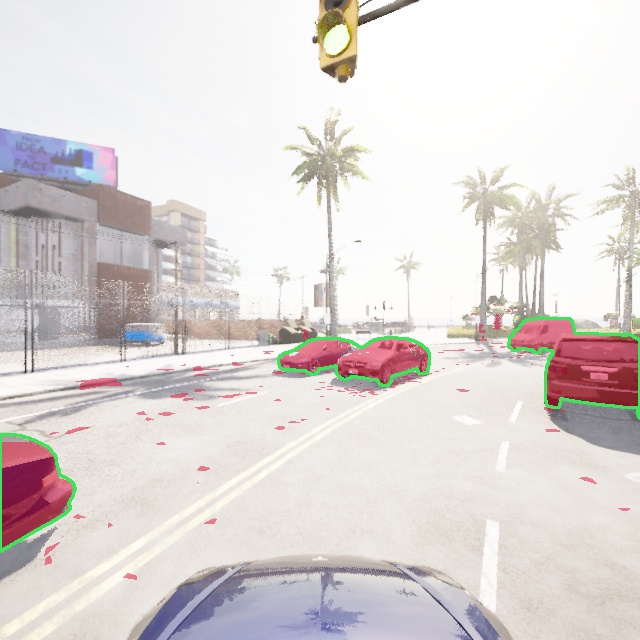} \\
  \includegraphics[width=0.19\linewidth]{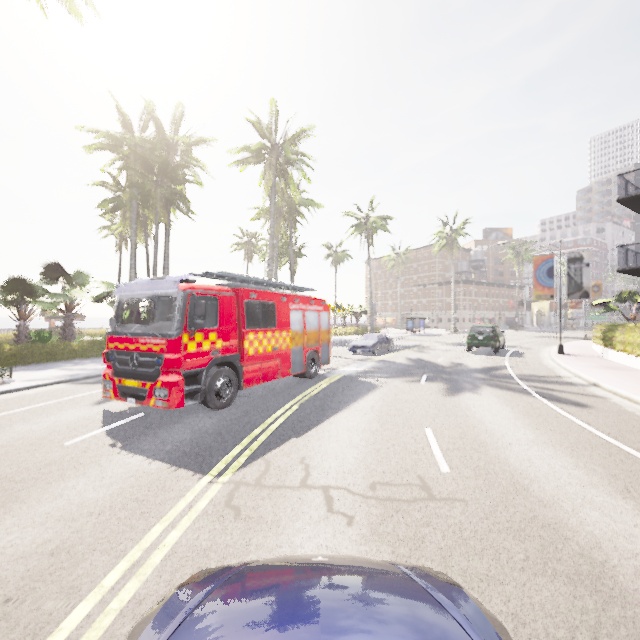} & \includegraphics[width=0.19\linewidth]{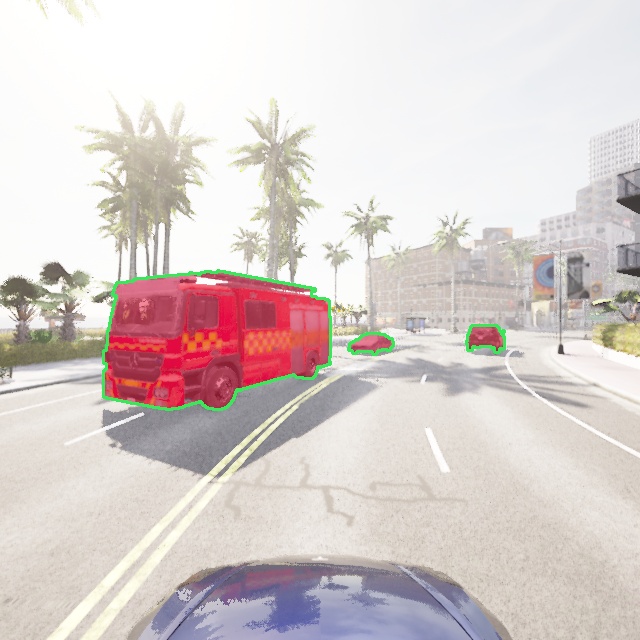} & \includegraphics[width=0.19\linewidth]{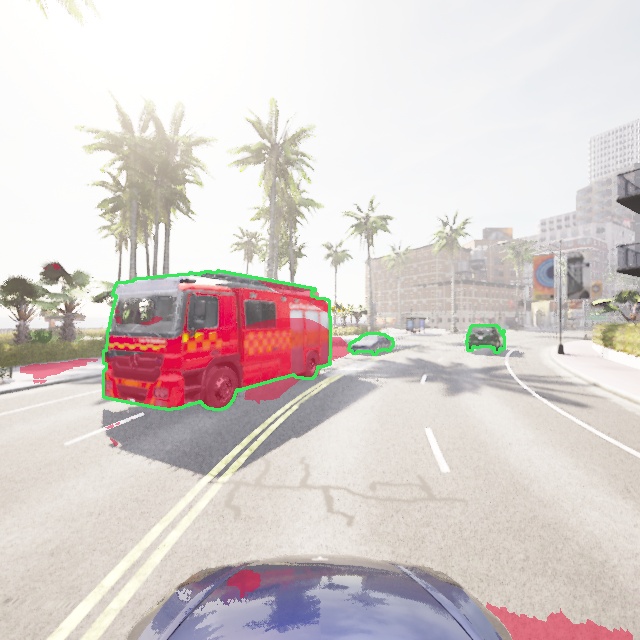} & \includegraphics[width=0.19\linewidth]{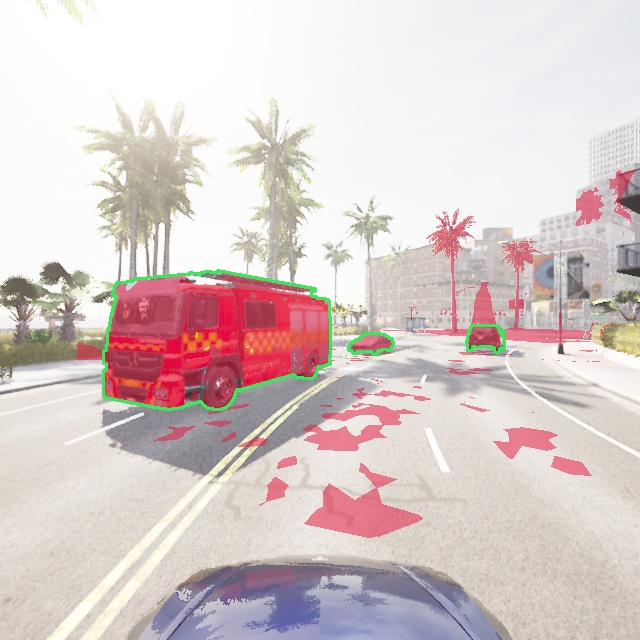} & \includegraphics[width=0.19\linewidth]{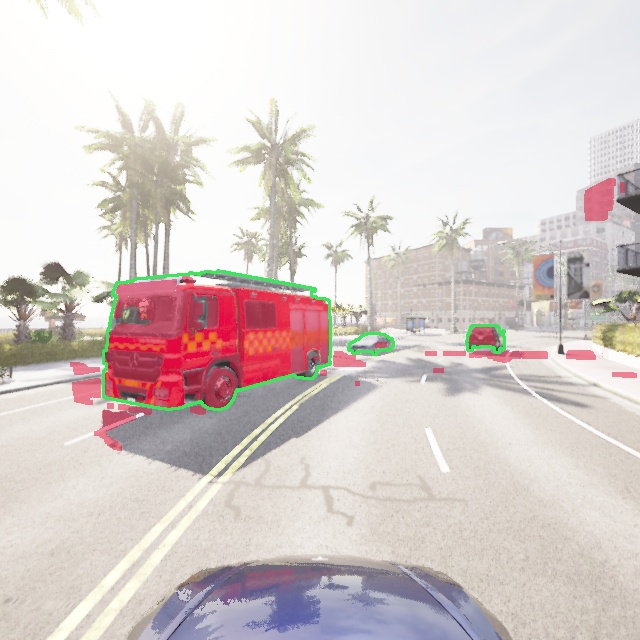} \\
  \end{tabular}
  \vspace{-2mm}
  \caption{\textbf{Moving-region masks.} Red fill: pixels the test marks as moving; green outline: ground-truth moving actors..}
  \label{fig:masks}
\end{figure*}

%% file: project/5-future_work.tex
\begingroup
\paragraph{Why a new benchmark.} To our knowledge, no public corpus tests a moving $360^\circ$ camera in traffic: HTO~\cite{hto} has unlabelled moving objects, OmniBlender~\cite{omniblender} and TartanGround~\cite{tartanground} have no traffic, Dur360BEV~\cite{dur360bev} needs calibration and identities from its authors, and U-S4D~\cite{stitch4d} uses static cameras. \dataname{} fills this gap and, unlike driving logs such as Argoverse~2, gives ground truth away from the driven path.
\endgroup

\begingroup
\paragraph{Possible integrations.} The components are portable: the cross-camera association supplies the dynamic layer that Cube-Splat~\cite{cubesplat} lists as future work, and the scene-flow test, driven by the estimated rig poses, can replace segmentation-based masking in panoramic pose front ends such as RIGOR~\cite{rigor}. Evaluating such combinations, and the $360^\circ$ setting on real panoramic capture, is the next step.
\endgroup

%% file: project/6-limitations.tex
\paragraph{The $360^\circ$ setting is tested only in simulation.} Argoverse~2 tests a real surround rig, but the single $360^\circ$ camera and ground truth away from the driven path exist only in \dataname. Simulation makes that evaluation exact: instance labels, actor trajectories and poses carry no annotation error, and traffic replays identically, so each ablation changes a single variable. It also omits what real panoramic capture adds: dual-lens cameras only approximate a shared optical centre, and stitching seams and exposure differences between lenses remain untested. To our knowledge, no public corpus offers such capture with labelled moving objects (Sec.~\ref{sec:discussion}); lifting this limitation needs a real recording with instance labels, or calibration and track identities released for an existing panoramic corpus.

\paragraph{The method is optimisation-based, so sequence length is limited.} The reconstructor fits one deformable scaffold to the whole clip by gradient descent, so memory and iteration cost grow with frame count and the clip is held in memory as a unit. A rig makes this worse: each instant supplies one view per camera, so a rig with $n$ cameras reaches the length at which a monocular fit tops out about $n$ times sooner. Longer sequences need overlapping windows whose scaffolds are stitched across the boundaries, or a fit that consumes frames incrementally. That the cross-camera association of Sec.~\ref{sec:static} already links tracks which were never optimised together suggests the stitching is tractable; the equivalent for whole scaffolds is not yet built.

%% file: project/7-conclusions.tex
Camera rigs are a common way for vehicles to see their surroundings, yet to our knowledge no prior work has reconstructed dynamic traffic from a moving rig without external poses, LiDAR or labels. \methodname{} ties all cameras to one body trajectory that also drives rig-aware structure-from-motion, links track fragments across cameras through time, and detects moving objects with an ego-motion-compensated scene-flow test. With its own estimated poses and the same monocular depth as the competitors, on \dataname{} it outperforms methods given ground-truth poses and, where applicable, 3D boxes, stays best away from the training path, and on Argoverse~2 reaches higher PSNR than box-based methods on held-out frames without any boxes.
We also built \dataname, a CARLA benchmark with ground truth away from the driven path, on which each part of the pipeline can be evaluated.
The components are portable, and Sec.~\ref{sec:discussion} names panoramic systems that could integrate them. Doing so, and evaluating on real panoramic capture, is the next step.

%% file: project/llm_statement.tex
Large language models (Claude and GPT-6) assisted with code implementation and debugging, the preparation of LaTeX tables and figures, and manuscript language editing and grammar. The authors verified all code, experimental results, citations, and text and take full responsibility for the content of this work.

%% file: supp.tex
\onecolumn

\setcounter{figure}{0}
\setcounter{table}{0}
\setcounter{equation}{0}
\renewcommand{\thefigure}{S\arabic{figure}}
\renewcommand{\thetable}{S\arabic{table}}
\renewcommand{\theequation}{S\arabic{equation}}
\renewcommand{\theHfigure}{S\arabic{figure}}
\renewcommand{\theHtable}{S\arabic{table}}
\renewcommand{\theHequation}{S\arabic{equation}}

\newlength{\suppWidthA}
\newlength{\suppWidthB}

\begin{center}
  {\Large\bf \methodname: Pose-Free 4D Reconstruction of Dynamic Urban Scenes\\
  from a Moving Camera Rig\par}
  \vspace{0.6em}
  {\large Supplementary Material\par}
  \vspace{1.2em}
\end{center}

\setlength{\suppWidthA}{\dimexpr(\linewidth-12pt)/6\relax}
\setlength{\suppWidthB}{\suppWidthA}

\section{Ablations on \dataname}
\label{sec:supp-carla}

All ablations below use a single \dataname{} sequence with $775$ rig views. Unless a caption states
otherwise, we score held-out front-face views and keep every other setting as in the main paper.
Valid, Static and Dyn denote PSNR over valid, static and moving pixels, respectively.

\begin{figure}[H]
\centering
\includegraphics[width=\linewidth,height=0.34\textheight,keepaspectratio]{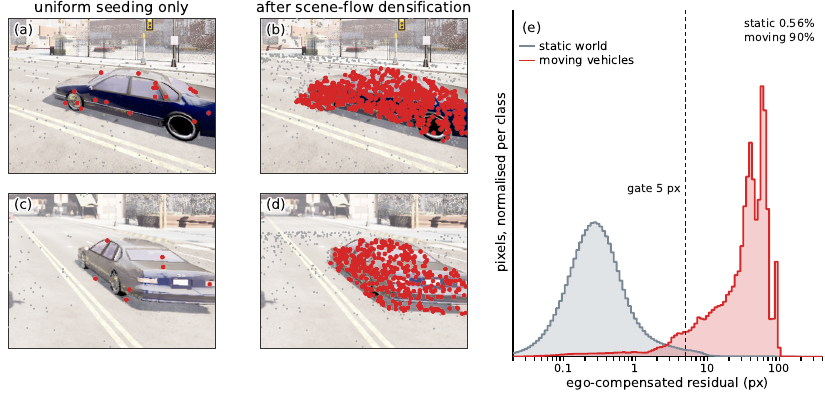}
\vspace{-2mm}
\caption{\textbf{Scene-flow densification and the motion test}. Grey: tracked points. Red: points classified as moving, \ie, whose motion after
compensating for the camera's own motion exceeds 5\,px, with isolated detections removed by a
$5{\times}5$ morphological opening.
\textbf{(a--d)} Two frames, tracked with uniformly seeded points only (left) and with additional
points seeded in moving regions (right); the right-hand set is the one used in the optimization.
\textbf{(e)} Distribution of this residual over all view pairs for static and moving pixels: the
5\,px threshold flags only $0.56\%$ of static pixels but $90\%$ of moving ones.}
\label{fig:app-sceneflow}
\end{figure}

\vfill
\begin{table}[H]
\small
\renewcommand{\arraystretch}{1.25}
\begin{minipage}[b]{0.55\linewidth}
\centering
\begin{tabular*}{\linewidth}{@{\extracolsep{\fill}}llccccc@{}}
\toprule
FOV & Poses\,/\,depth & PSNR$\uparrow$ & Valid$\uparrow$ & Static$\uparrow$ & Dyn$\uparrow$ & SSIM$\uparrow$ \\
\midrule
$90^\circ$ & GT\,/\,GT        & \textbf{23.54} & \textbf{26.89} & \textbf{28.10} & 18.64 & \textbf{0.868} \\
$95^\circ$ & GT\,/\,GT        & 23.31 & 26.40 & 27.54 & \textbf{18.80} & 0.862 \\
$95^\circ$ & COLMAP\,/\,GT    & 23.44 & 26.53 & 27.75 & 18.49 & 0.862 \\
$95^\circ$ & COLMAP\,/\,M3D & 23.37 & 26.10 & 27.11 & 18.05 & 0.852 \\
\bottomrule
\end{tabular*}
\end{minipage}\hfill
\begin{minipage}[b]{0.42\linewidth}
\centering
\begin{tabular*}{\linewidth}{@{\extracolsep{\fill}}lcc@{}}
\toprule
 & unscaled & per-frame median scaling \\
\midrule
AbsRel$\downarrow$             & 0.287 & \textbf{0.077} \\
RMSE (m)$\downarrow$           & 6.64  & \textbf{4.40} \\
RMSE$_{\log}\downarrow$        & 0.379 & \textbf{0.157} \\
$\delta_{1.25}$ (\%)$\uparrow$   & 12.2 & \textbf{91.2} \\
$\delta_{1.25^2}$ (\%)$\uparrow$ & 85.3 & \textbf{97.6} \\
median scale                   & 1.377 & --- \\
\bottomrule
\end{tabular*}
\end{minipage}
\par\vspace{1mm}
\begin{minipage}[t]{0.55\linewidth}
\caption{\textbf{Reconstruction quality vs.\ per-face FOV and input source.} FOV is the per-face field of view of the input images. Whatever
the input FOV, all variants are evaluated by rendering the same $90^\circ$ front camera and comparing with the same ground-truth images, so the rows are directly comparable. Replacing ground-truth (GT) poses and depth with COLMAP poses and Metric3D (M3D) depth barely affects reconstruction quality.}
\label{tab:app-fov-psnr}
\end{minipage}\hfill
\begin{minipage}[t]{0.42\linewidth}
\caption{\textbf{Accuracy of the estimated depth against the simulator's ground-truth depth}
($90^\circ$ rig, all rig views, ground truth within 62\,m, ego-vehicle pixels excluded). Almost the
whole error is one scale factor: the estimated depth places the scene $27\%$ too close.}
\label{tab:app-depth}
\end{minipage}
\end{table}

\clearpage
\begin{table}[H]
\small
\renewcommand{\arraystretch}{1.5}
\begin{minipage}[b]{0.53\linewidth}
\centering
\begin{tabular*}{\linewidth}{@{\extracolsep{\fill}}lcc@{}}
\toprule
 & ours, mono & ours, rig \\
 & ($175$ views) & ($775$ views) \\
\midrule
\multicolumn{3}{@{}l}{\emph{moving-pixel mask, P\,/\,R\,/\,IoU}} \\
uniform seeding $+$ gate & 0.55\,/\,\textbf{0.52}\,/\,0.37 & \textbf{0.72}\,/\,0.45\,/\,\textbf{0.39} \\
$+$ densification \emph{(fit mask)} & 0.62\,/\,\textbf{0.95}\,/\,0.60 & \textbf{0.86}\,/\,0.93\,/\,\textbf{0.81} \\
IoU gained & $+0.23$ & $\mathbf{+0.42}$ \\
\midrule
\multicolumn{3}{@{}l}{\emph{novel-view synthesis on \textbf{front-face} views, PSNR$\uparrow$}} \\
GT poses, on path      & 23.46 & \textbf{23.54} \\
GT poses, off path     & 20.31 & \textbf{21.96} \\
COLMAP poses, on path  & 20.05 & \textbf{23.40} \\
COLMAP poses, off path & 18.44 & \textbf{21.75} \\
\quad best $\to$ worst & $-5.02$ & $\mathbf{-1.79}$ \\
\bottomrule
\end{tabular*}
\end{minipage}\hfill
\begin{minipage}[b]{0.44\linewidth}
\centering
\begin{tabular*}{\linewidth}{@{\extracolsep{\fill}}lrr@{}}
\toprule
Configuration & cm$\downarrow$ & deg$\downarrow$ \\
\midrule
\multicolumn{3}{@{}l}{\emph{COLMAP, full rig, global mapper}} \\
$90^\circ$ (exact tiling) & 2.112 & 0.0550 \\
$95^\circ$                & \textbf{1.284} & \textbf{0.0328} \\
$100^\circ$               & 1.505 & 0.0417 \\
\midrule
\multicolumn{3}{@{}l}{\emph{COLMAP, full rig, incremental mapper}} \\
$90^\circ$  & 2.503 & 0.0643 \\
$95^\circ$  & 2.611 & 0.0598 \\
$100^\circ$ & 3.954 & 0.0771 \\
\midrule
\multicolumn{3}{@{}l}{\emph{references, single front face, $90^\circ$}} \\
COLMAP      & 34.81 & 0.7415 \\
DROID-SLAM  & 36.91 & 0.5562 \\
\bottomrule
\end{tabular*}
\end{minipage}
\par\vspace{1mm}
\begin{minipage}[t]{0.53\linewidth}
\caption{\textbf{Monocular vs.\ panoramic input.} Same pipeline and hyperparameters. The mask rows
use each input's own views. The panoramic input is more robust to leaving the driven path and to
estimated poses, and densification improves it more.}
\label{tab:app-mono}
\end{minipage}\hfill
\begin{minipage}[t]{0.44\linewidth}
\caption{\textbf{Camera recovery vs.\ per-face FOV.} Errors after Sim(3) alignment to ground truth;
every rig configuration registers all views. With the global mapper, $95^\circ$ gives the lowest error;
the incremental mapper is worse at every FOV. A single front camera, the input the baselines receive,
is an order of magnitude worse than any rig configuration.}
\label{tab:app-fov-pose}
\end{minipage}
\end{table}

\vfill
\begin{table}[H]
\small
\renewcommand{\arraystretch}{1.5}
\begin{minipage}[b]{0.42\linewidth}
\centering
\begin{tabular*}{\linewidth}{@{\extracolsep{\fill}}lcccc@{}}
\toprule
Scale cap & PSNR$\uparrow$ & SSIM$\uparrow$ & Valid$\uparrow$ & Dyn$\uparrow$ \\
\midrule
uncapped (default) & 19.83 & 0.809 & 20.99 & 12.24 \\
$0.2$              & 20.46 & 0.817 & 21.45 & 12.21 \\
$0.3$              & 20.63 & 0.824 & 21.73 & 12.07 \\
$0.5$              & 20.71 & 0.826 & 21.78 & 12.02 \\
$\mathbf{1.0}$     & \textbf{20.81} & 0.829 & 22.00 & \textbf{12.32} \\
$2.0$              & 20.80 & \textbf{0.831} & \textbf{22.08} & 12.22 \\
\bottomrule
\end{tabular*}
\end{minipage}\hfill
\begin{minipage}[b]{0.55\linewidth}
\centering
\begin{tabular*}{\linewidth}{@{\extracolsep{\fill}}lcccc@{}}
\toprule
Change from the default & PSNR$\uparrow$ & SSIM$\uparrow$ & Valid$\uparrow$ & Dyn$\uparrow$ \\
\midrule
\multicolumn{5}{@{}l}{\emph{one change at a time}} \\
position LR $1.6{\times}10^{-3}$   & 20.36 & 0.816 & 21.45 & \textbf{12.40} \\
\emph{(defaults)}                  & 19.83 & 0.809 & 20.99 & 12.24 \\
densify percent-dense $0.2$        & 18.91 & 0.783 & 19.64 & 11.52 \\
depth boundary th.\ $10^{3}$       & 18.86 & 0.762 & 18.85 & 12.37 \\
RGB loss masked by depth           & 18.10 & 0.772 & 18.36 & 10.56 \\
\midrule
\multicolumn{5}{@{}l}{\emph{on top of the scale cap $1.0$}} \\
cap alone                            & 20.81 & 0.829 & 22.00 & 12.32 \\
$+$ position LR $1.6{\times}10^{-3}$ \emph{(ours)} & \textbf{20.85} & \textbf{0.834} & \textbf{22.19} & 12.12 \\
$+$ position LR $5{\times}10^{-3}$   & 20.76 & 0.833 & 22.07 & 11.89 \\
\bottomrule
\end{tabular*}
\end{minipage}
\par\vspace{1mm}
\begin{minipage}[t]{0.42\linewidth}
\caption{\textbf{Gaussian scale cap}, static warm-up stage. Each Gaussian's scale is clamped to at
most the given value. Capping has the largest effect of all settings we varied: $+0.98$\,dB PSNR, two
thirds of which is already reached at $0.2$, with no further gain beyond $1.0$. We use $1.0$
throughout the paper.}
\label{tab:app-cap}
\end{minipage}\hfill
\begin{minipage}[t]{0.55\linewidth}
\caption{\textbf{Remaining warm-stage factors}, same protocol as Table~\ref{tab:app-cap}. Changed
one at a time from the defaults, only the position learning rate helps ($+0.53$\,dB); the other three
changes cost $0.9$--$1.7$\,dB.}
\label{tab:app-hparam}
\end{minipage}
\end{table}

\vfill
\clearpage
\section{Additional qualitative comparison on Argoverse~2}
\label{sec:supp-av2}

\vfill
\begin{figure}[H]
\centering
\setlength{\tabcolsep}{1pt}
\renewcommand{\arraystretch}{0.6}
\begin{tabular}{cccccc}
\scriptsize GT & \scriptsize OmniRe & \scriptsize Street Gaussians & \scriptsize PVG & \scriptsize Deformable-GS &
\tikz[remember picture,baseline=(sha.base)]\node[inner sep=0pt](sha){\scriptsize\textbf{\methodname{}~(Ours)}}; \\
\includegraphics[width=\suppWidthA]{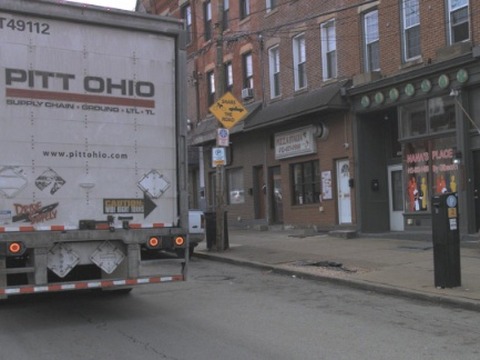} &
\includegraphics[width=\suppWidthA]{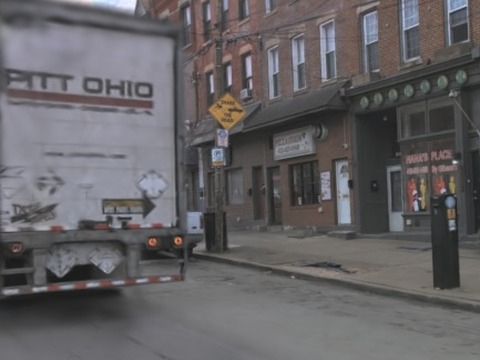} &
\includegraphics[width=\suppWidthA]{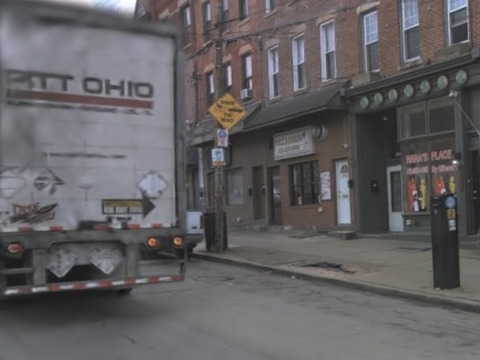} &
\includegraphics[width=\suppWidthA]{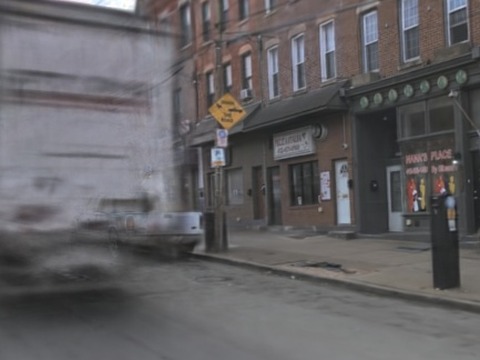} &
\includegraphics[width=\suppWidthA]{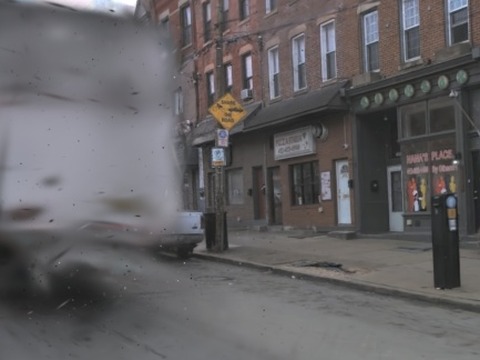} &
\tikz[remember picture,baseline=(sa0.south)]\node[inner sep=0pt](sa0){\includegraphics[width=\suppWidthA]{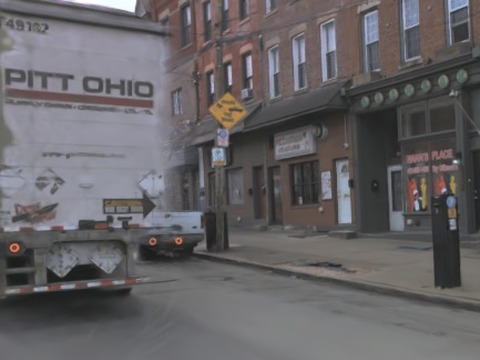}}; \\
\includegraphics[width=\suppWidthA]{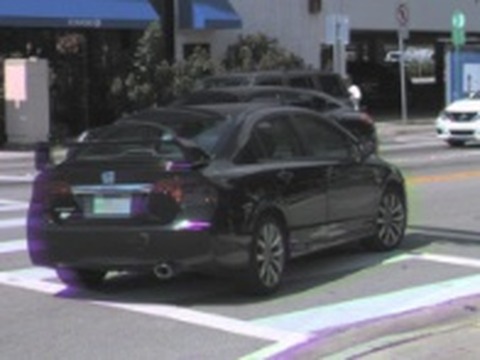} &
\includegraphics[width=\suppWidthA]{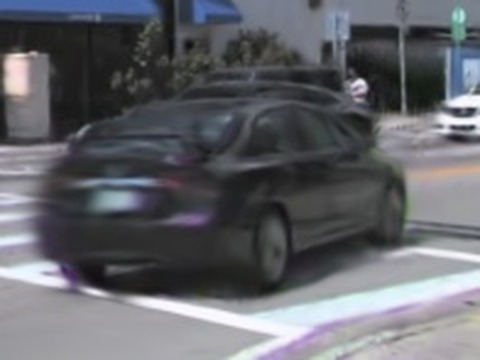} &
\includegraphics[width=\suppWidthA]{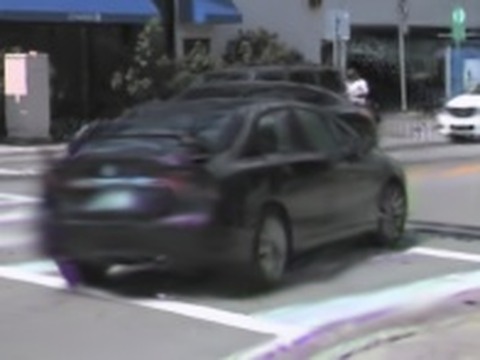} &
\includegraphics[width=\suppWidthA]{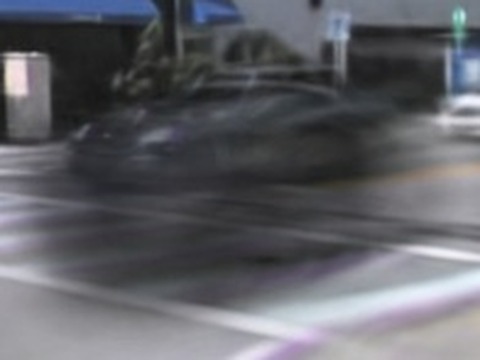} &
\includegraphics[width=\suppWidthA]{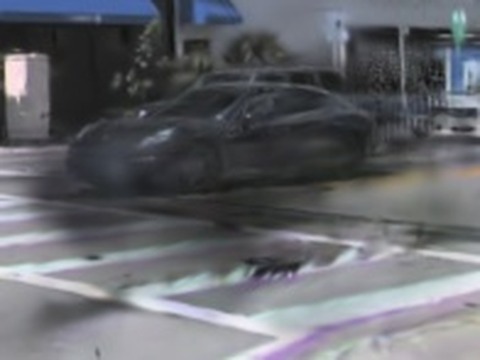} &
\tikz[remember picture,baseline=(sa1.south)]\node[inner sep=0pt](sa1){\includegraphics[width=\suppWidthA]{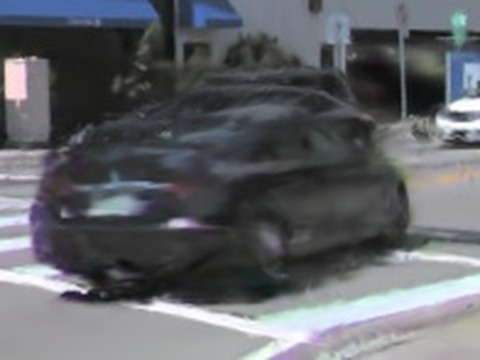}}; \\
\includegraphics[width=\suppWidthA]{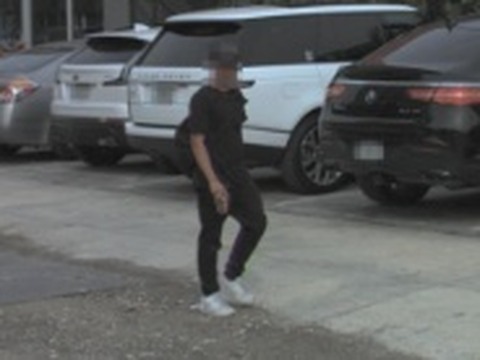} &
\includegraphics[width=\suppWidthA]{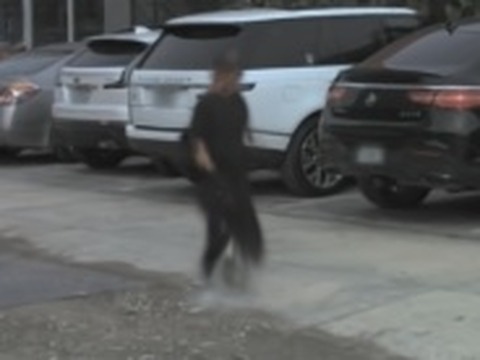} &
\includegraphics[width=\suppWidthA]{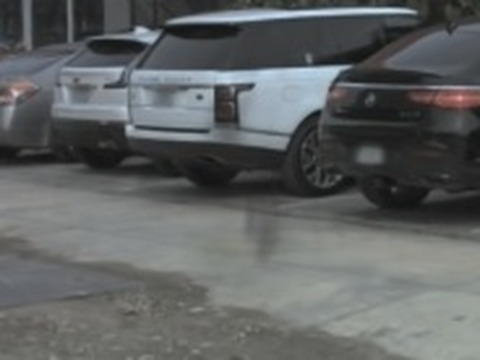} &
\includegraphics[width=\suppWidthA]{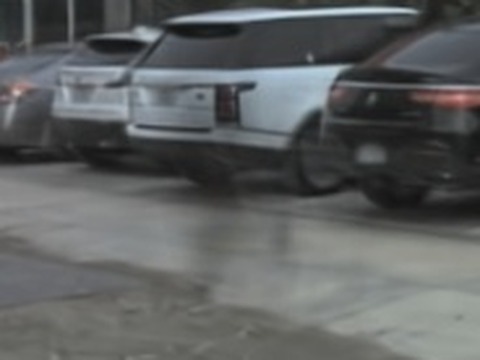} &
\includegraphics[width=\suppWidthA]{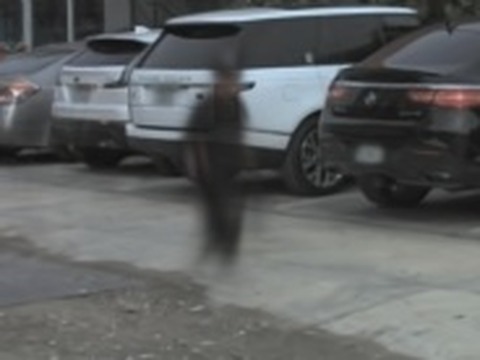} &
\tikz[remember picture,baseline=(sa2.south)]\node[inner sep=0pt](sa2){\includegraphics[width=\suppWidthA]{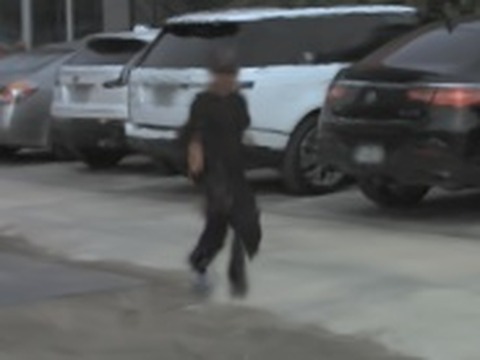}}; \\
\includegraphics[width=\suppWidthA]{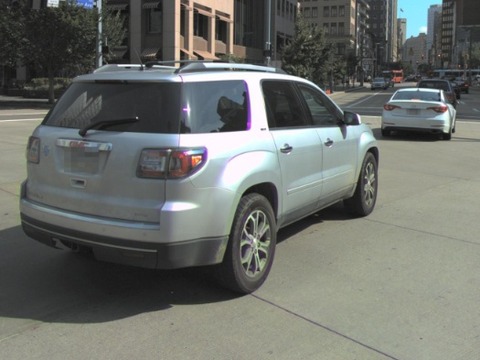} &
\includegraphics[width=\suppWidthA]{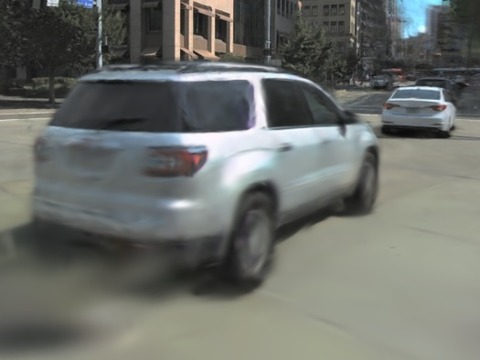} &
\includegraphics[width=\suppWidthA]{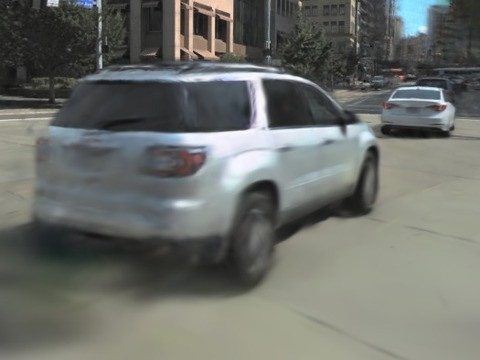} &
\includegraphics[width=\suppWidthA]{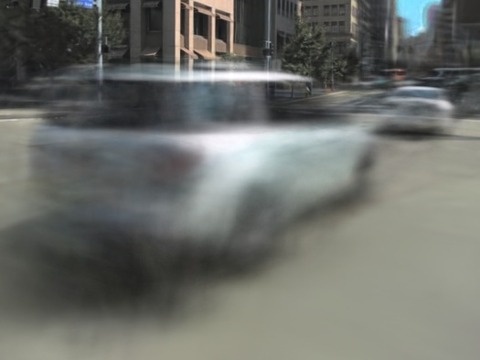} &
\includegraphics[width=\suppWidthA]{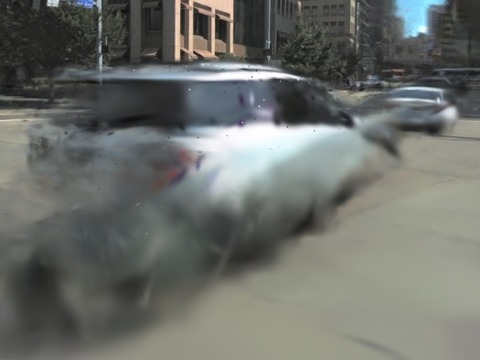} &
\tikz[remember picture,baseline=(sa3.south)]\node[inner sep=0pt](sa3){\includegraphics[width=\suppWidthA]{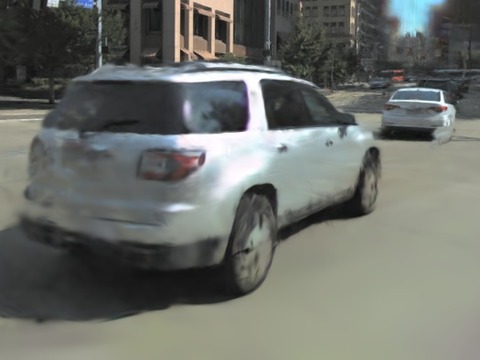}}; \\
\includegraphics[width=\suppWidthA]{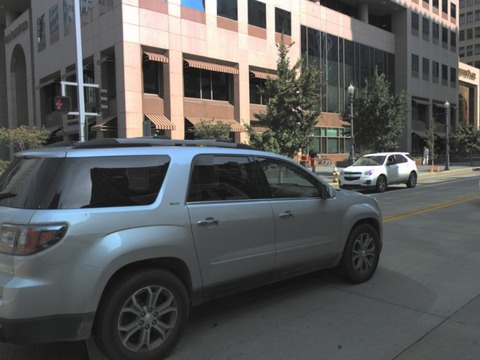} &
\includegraphics[width=\suppWidthA]{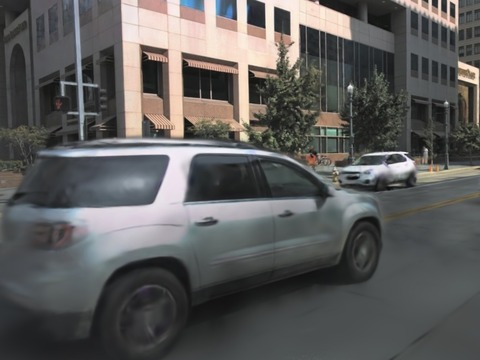} &
\includegraphics[width=\suppWidthA]{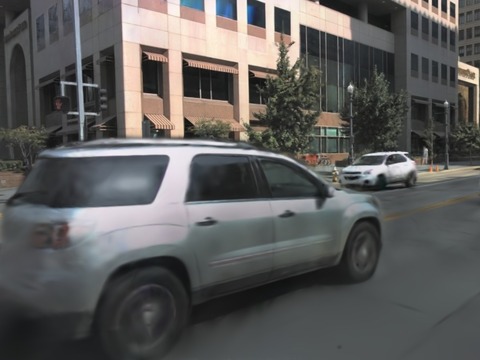} &
\includegraphics[width=\suppWidthA]{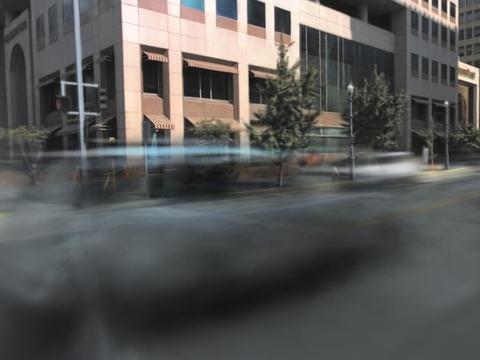} &
\includegraphics[width=\suppWidthA]{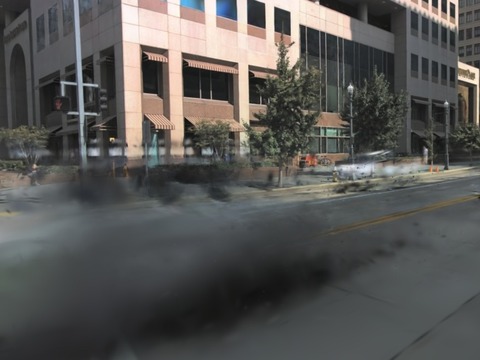} &
\tikz[remember picture,baseline=(sa4.south)]\node[inner sep=0pt](sa4){\includegraphics[width=\suppWidthA]{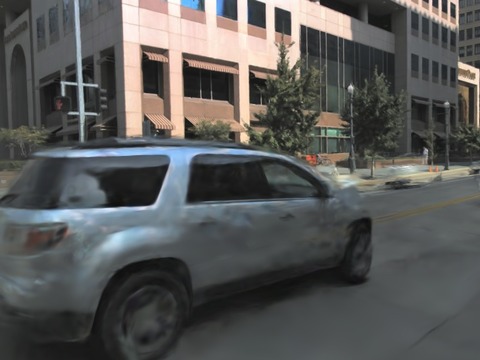}}; \\
\includegraphics[width=\suppWidthA]{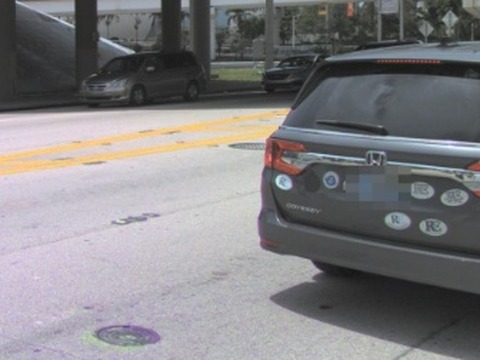} &
\includegraphics[width=\suppWidthA]{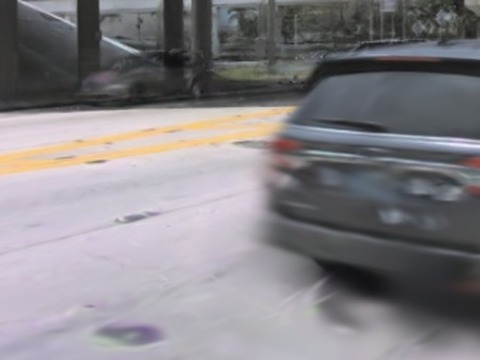} &
\includegraphics[width=\suppWidthA]{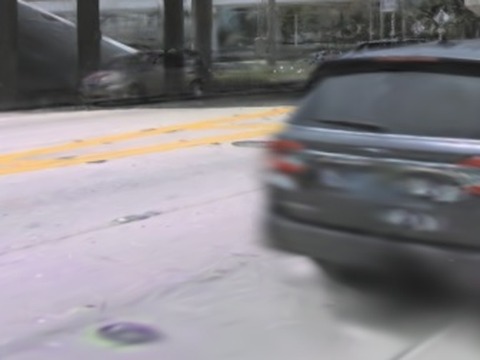} &
\includegraphics[width=\suppWidthA]{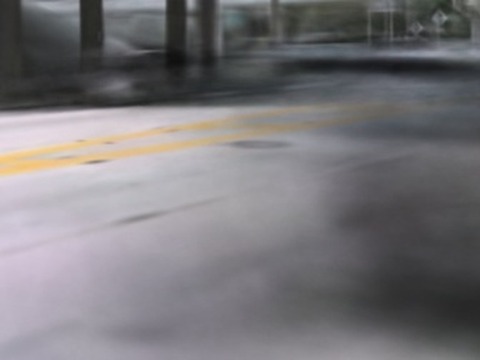} &
\includegraphics[width=\suppWidthA]{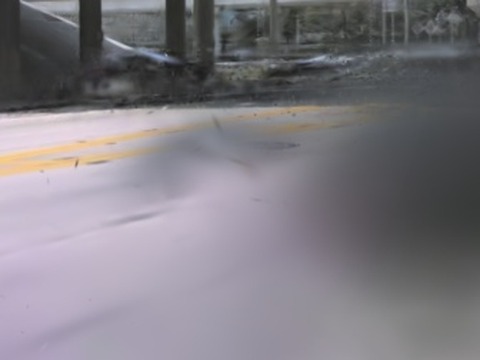} &
\tikz[remember picture,baseline=(sa5.south)]\node[inner sep=0pt](sa5){\includegraphics[width=\suppWidthA]{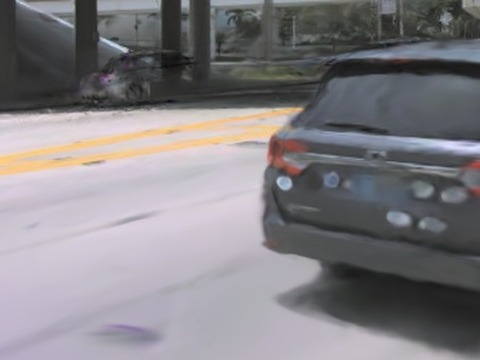}}; \\
\end{tabular}
\begin{tikzpicture}[remember picture,overlay]\draw[line width=1.3pt,black!85] ($(sha.north -| sa0.west)+(-1.6pt,1.6pt)$) rectangle ($(sa5.south east)+(1.6pt,-1.6pt)$);\end{tikzpicture}
\caption{\textbf{Additional qualitative comparison on Argoverse~2.} Held-out frames, never seen in training, with matched inputs for all methods (Metric3D depth, logged vehicle poses; OmniRe and Street Gaussians also use 3D boxes).}
\label{fig:supp-av2-a}
\end{figure}
\vfill

\clearpage
\vspace*{\fill}
\begin{figure}[H]
\centering
\setlength{\tabcolsep}{1pt}
\renewcommand{\arraystretch}{0.6}
\begin{tabular}{cccccc}
\scriptsize GT & \scriptsize OmniRe & \scriptsize Street Gaussians & \scriptsize PVG & \scriptsize Deformable-GS &
\tikz[remember picture,baseline=(shb.base)]\node[inner sep=0pt](shb){\scriptsize\textbf{\methodname{}~(Ours)}}; \\
\includegraphics[width=\suppWidthB]{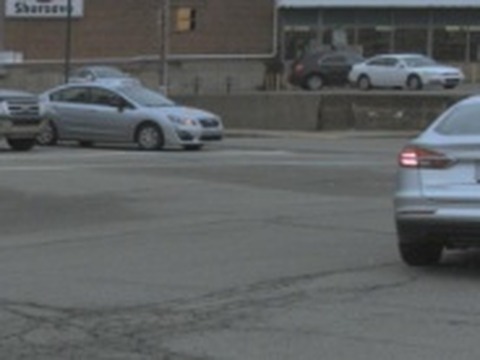} &
\includegraphics[width=\suppWidthB]{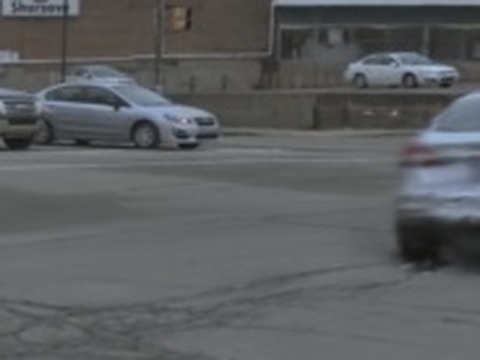} &
\includegraphics[width=\suppWidthB]{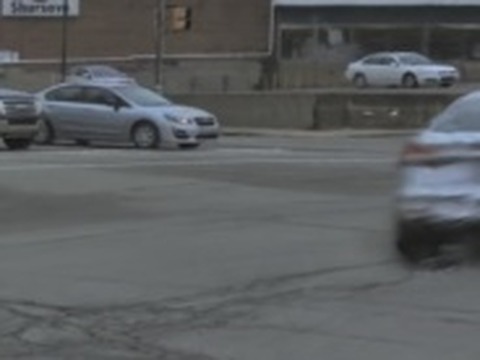} &
\includegraphics[width=\suppWidthB]{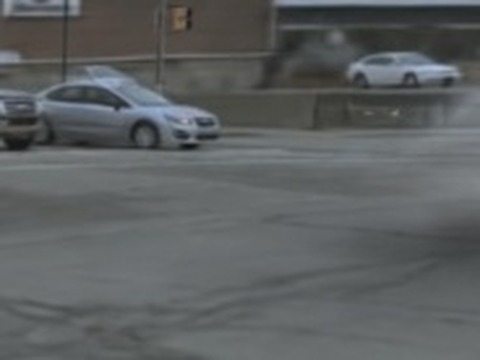} &
\includegraphics[width=\suppWidthB]{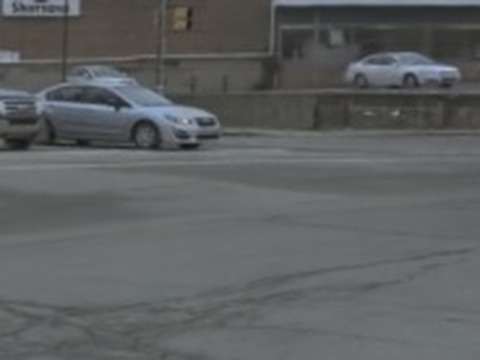} &
\tikz[remember picture,baseline=(sb0.south)]\node[inner sep=0pt](sb0){\includegraphics[width=\suppWidthB]{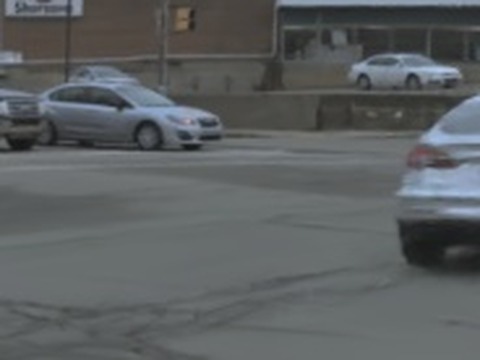}}; \\
\includegraphics[width=\suppWidthB]{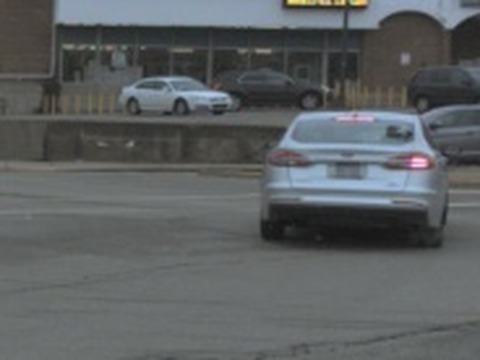} &
\includegraphics[width=\suppWidthB]{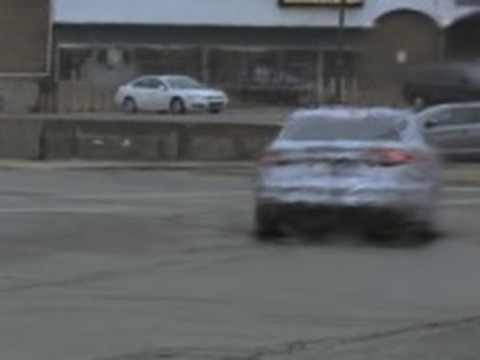} &
\includegraphics[width=\suppWidthB]{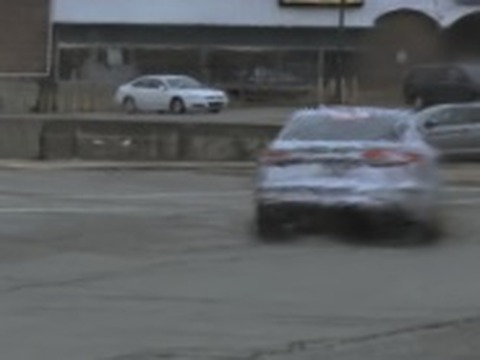} &
\includegraphics[width=\suppWidthB]{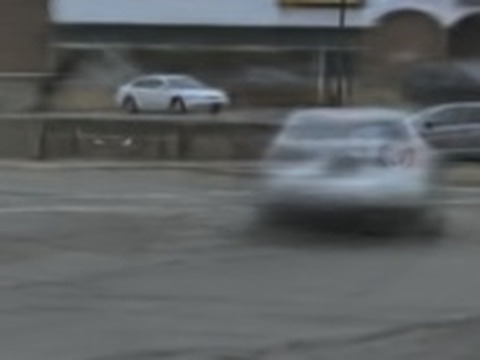} &
\includegraphics[width=\suppWidthB]{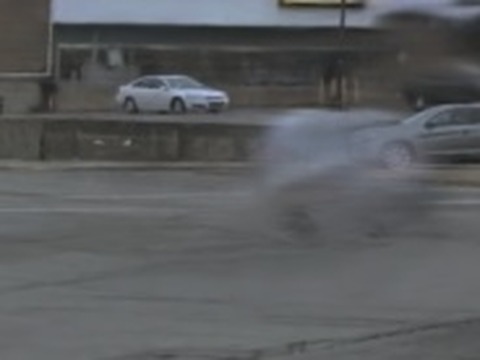} &
\tikz[remember picture,baseline=(sb1.south)]\node[inner sep=0pt](sb1){\includegraphics[width=\suppWidthB]{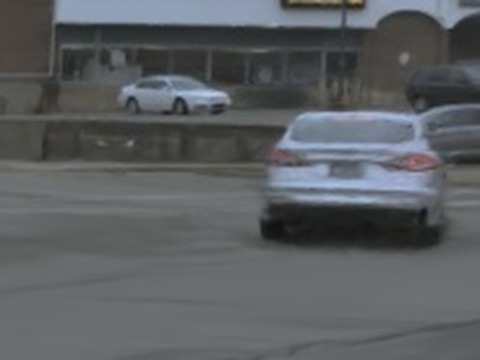}}; \\
\includegraphics[width=\suppWidthB]{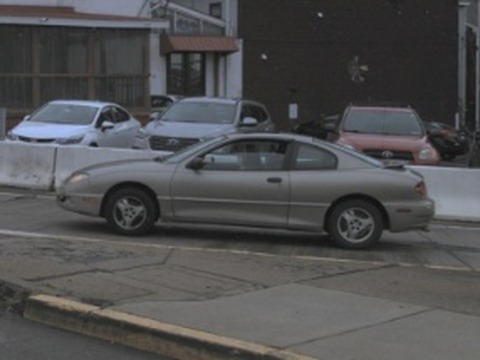} &
\includegraphics[width=\suppWidthB]{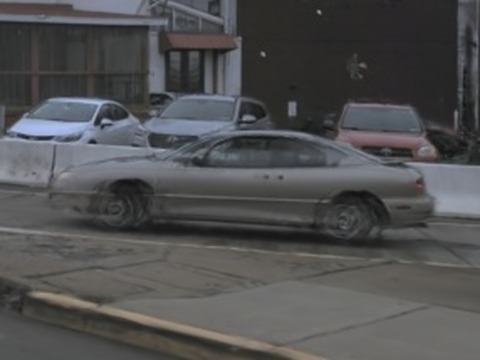} &
\includegraphics[width=\suppWidthB]{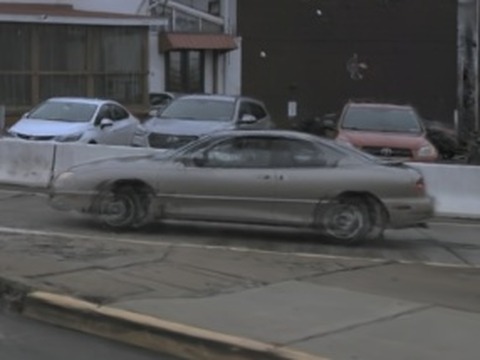} &
\includegraphics[width=\suppWidthB]{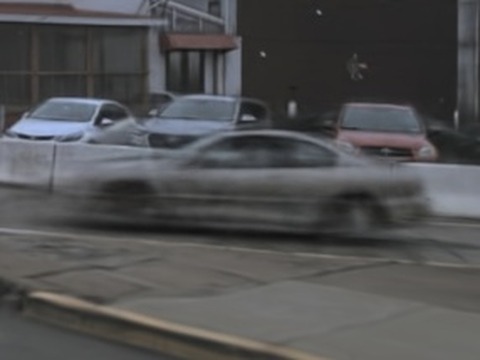} &
\includegraphics[width=\suppWidthB]{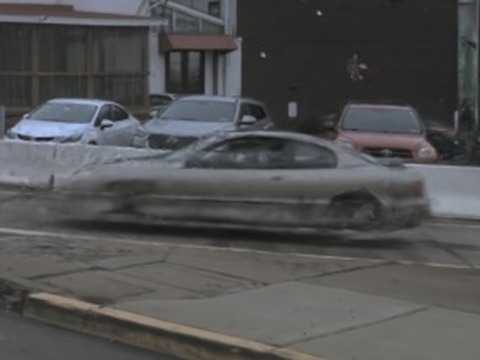} &
\tikz[remember picture,baseline=(sb2.south)]\node[inner sep=0pt](sb2){\includegraphics[width=\suppWidthB]{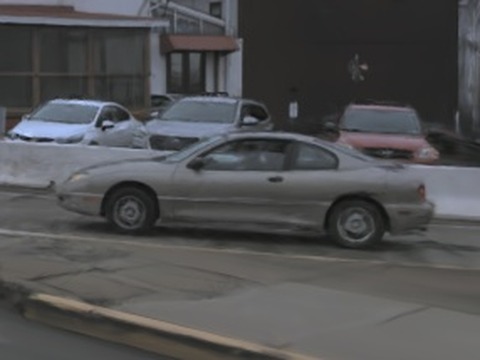}}; \\
\includegraphics[width=\suppWidthB]{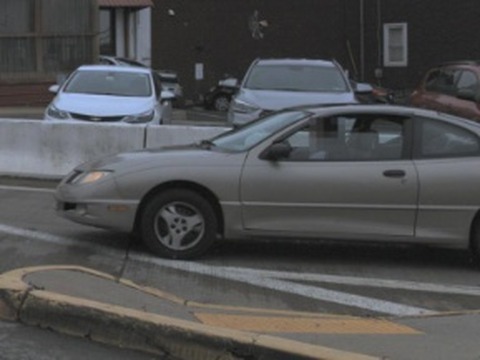} &
\includegraphics[width=\suppWidthB]{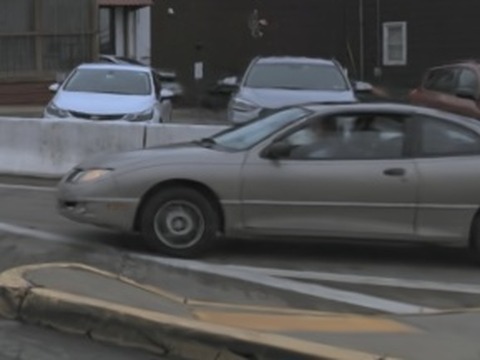} &
\includegraphics[width=\suppWidthB]{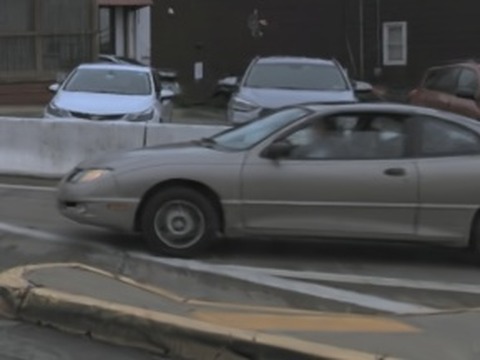} &
\includegraphics[width=\suppWidthB]{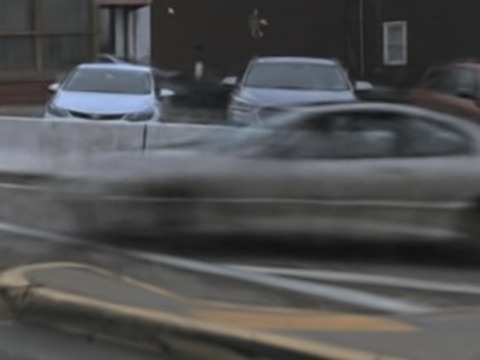} &
\includegraphics[width=\suppWidthB]{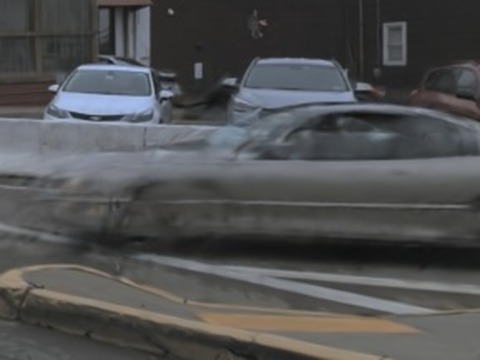} &
\tikz[remember picture,baseline=(sb3.south)]\node[inner sep=0pt](sb3){\includegraphics[width=\suppWidthB]{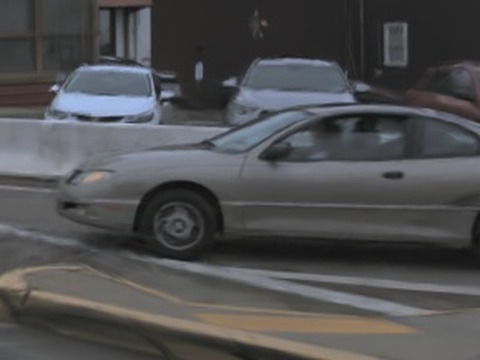}}; \\
\includegraphics[width=\suppWidthB]{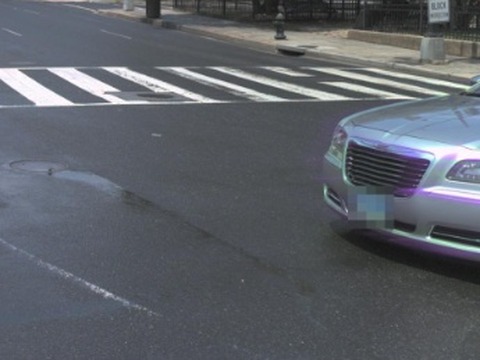} &
\includegraphics[width=\suppWidthB]{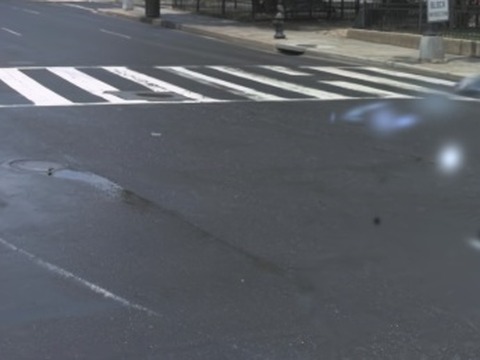} &
\includegraphics[width=\suppWidthB]{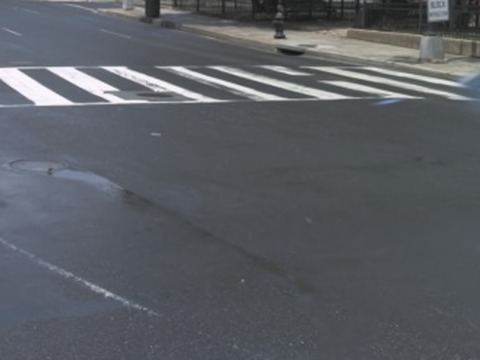} &
\includegraphics[width=\suppWidthB]{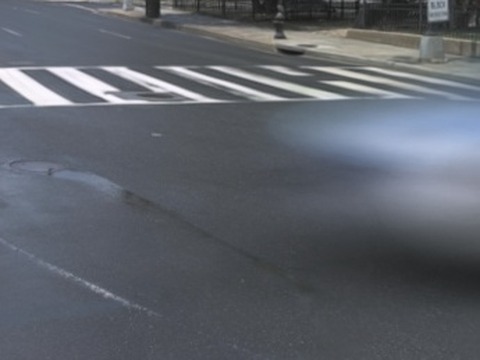} &
\includegraphics[width=\suppWidthB]{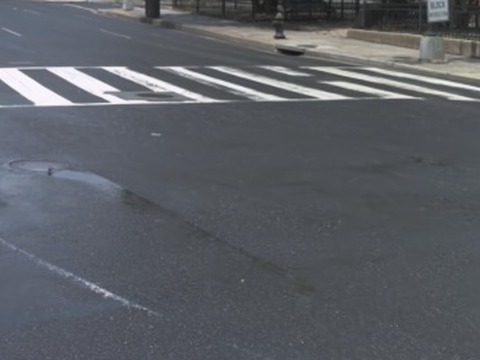} &
\tikz[remember picture,baseline=(sb4.south)]\node[inner sep=0pt](sb4){\includegraphics[width=\suppWidthB]{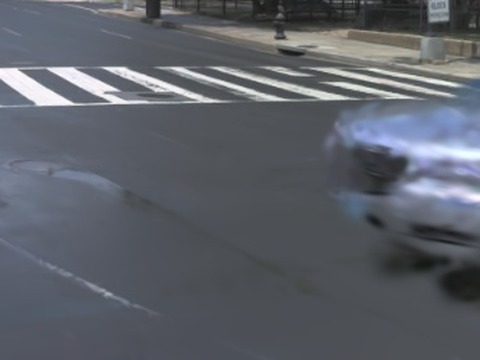}}; \\
\includegraphics[width=\suppWidthB]{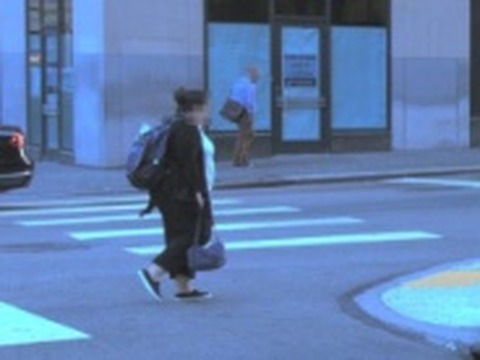} &
\includegraphics[width=\suppWidthB]{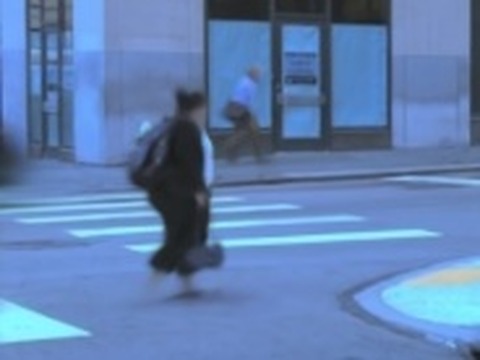} &
\includegraphics[width=\suppWidthB]{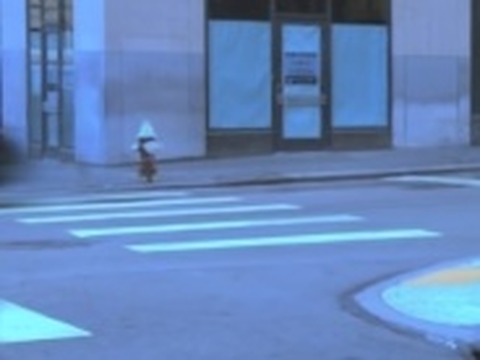} &
\includegraphics[width=\suppWidthB]{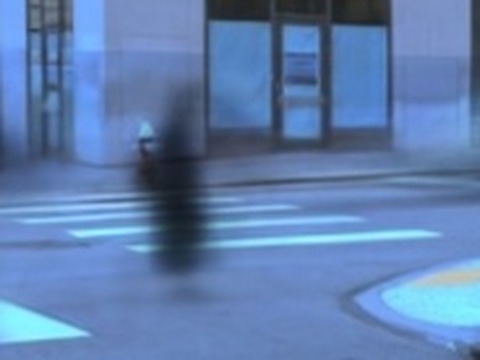} &
\includegraphics[width=\suppWidthB]{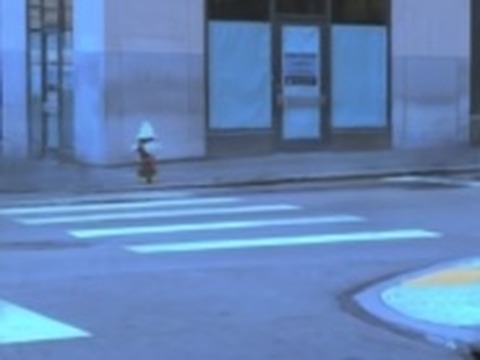} &
\tikz[remember picture,baseline=(sb5.south)]\node[inner sep=0pt](sb5){\includegraphics[width=\suppWidthB]{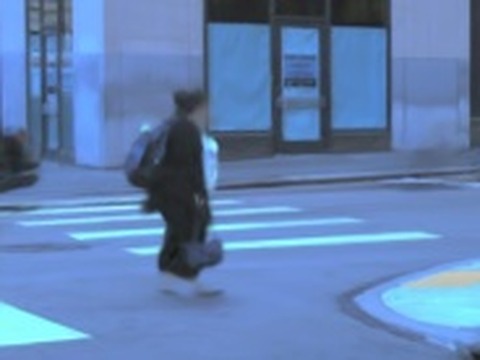}}; \\
\end{tabular}
\begin{tikzpicture}[remember picture,overlay]\draw[line width=1.3pt,black!85] ($(shb.north -| sb0.west)+(-1.6pt,1.6pt)$) rectangle ($(sb5.south east)+(1.6pt,-1.6pt)$);\end{tikzpicture}
\caption{\textbf{Additional qualitative comparison on Argoverse~2 (continued).} Same protocol as Fig.~\ref{fig:supp-av2-a}.}
\label{fig:supp-av2-b}
\end{figure}
\vfill